\documentclass{article}

\usepackage[final,main]{neurips_2026}

\usepackage[utf8]{inputenc}
\usepackage[T1]{fontenc}
\usepackage{hyperref}
\usepackage{url}
\usepackage{booktabs}
\usepackage{amsfonts}
\usepackage{nicefrac}
\usepackage{microtype}
\usepackage[table]{xcolor}
\usepackage{graphicx}
\usepackage{subcaption}
\usepackage{float}
\usepackage{makecell}
\usepackage{longtable}
\usepackage{enumitem}
\usepackage{amsmath}
\usepackage{amssymb}
\usepackage{mathtools}
\usepackage{amsthm}
\usepackage{dsfont}
\usepackage[capitalize,noabbrev]{cleveref}
\usepackage[disable,textsize=tiny]{todonotes}
\usepackage{xspace}
\usepackage{multirow}

\definecolor{bluecolor}{RGB}{0,0,180}

\newcommand{\eg}{\textit{e.g.}\xspace}

\theoremstyle{plain}

\theoremstyle{definition}

\theoremstyle{remark}

\title{QGround: Condition-Wise Evidence Aggregation for 3D Grounding with 2D VLMs}

\author{Fengyun Wang$^{1}$ \quad
  Jian Wang$^{2}$ \quad
  Dingwei Zhang$^{3}$ \quad
  Jinhui Tang$^{3}$ \quad
  Qianru Sun$^{1,*}$ \\
  $^{1}$School of Computing and Information Systems, Singapore Management University \\
  $^{2}$School of Computer Science, Nanjing University of Posts and Telecommunications \\
  $^{3}$School of Computer Science and Engineering, Nanjing University of Science and Technology \\
  $^{*}$Corresponding author: \texttt{qianrusun@smu.edu.sg}
}

\begin{document}

\maketitle

\begin{abstract}
Using 2D vision-language models (VLMs) for 3D grounding raises a decision-formulation problem: how should image-level evidence be turned into a 3D object decision?
This problem matters as pretrained 2D VLMs provide strong visual-semantic evidence, while 3D grounding requires disambiguating objects in cluttered scenes.
Current VLM-based formulations make this conversion holistically: the model either selects one object from a rendered candidate set or assigns one overall match judgment to each candidate.
Such decisions obscure the evidence needed for disambiguation, since different candidates may satisfy different subsets of the category, attribute, and relational cues.
In this work, we reformulate 3D grounding with 2D VLMs as condition-wise evidence aggregation.
The reformulation follows three principles: use natural object-centric images rather than rendered candidate images; read the referring expression condition by condition rather than as one holistic query; and use model preference rather than a hard match output as grounding evidence.
We instantiate these principles in QGround, a training-free implementation of this decision formulation.
Experiments on ScanRefer and Nr3D show improved grounding performance, with analyses demonstrating stronger candidate disambiguation and more interpretable decisions.
Code is available at \url{https://github.com/fereenwong/QGround}.

\end{abstract}

\section{Introduction}
\label{sec:intro}

\begin{figure}[!t]
\centering
\includegraphics[width=\linewidth]{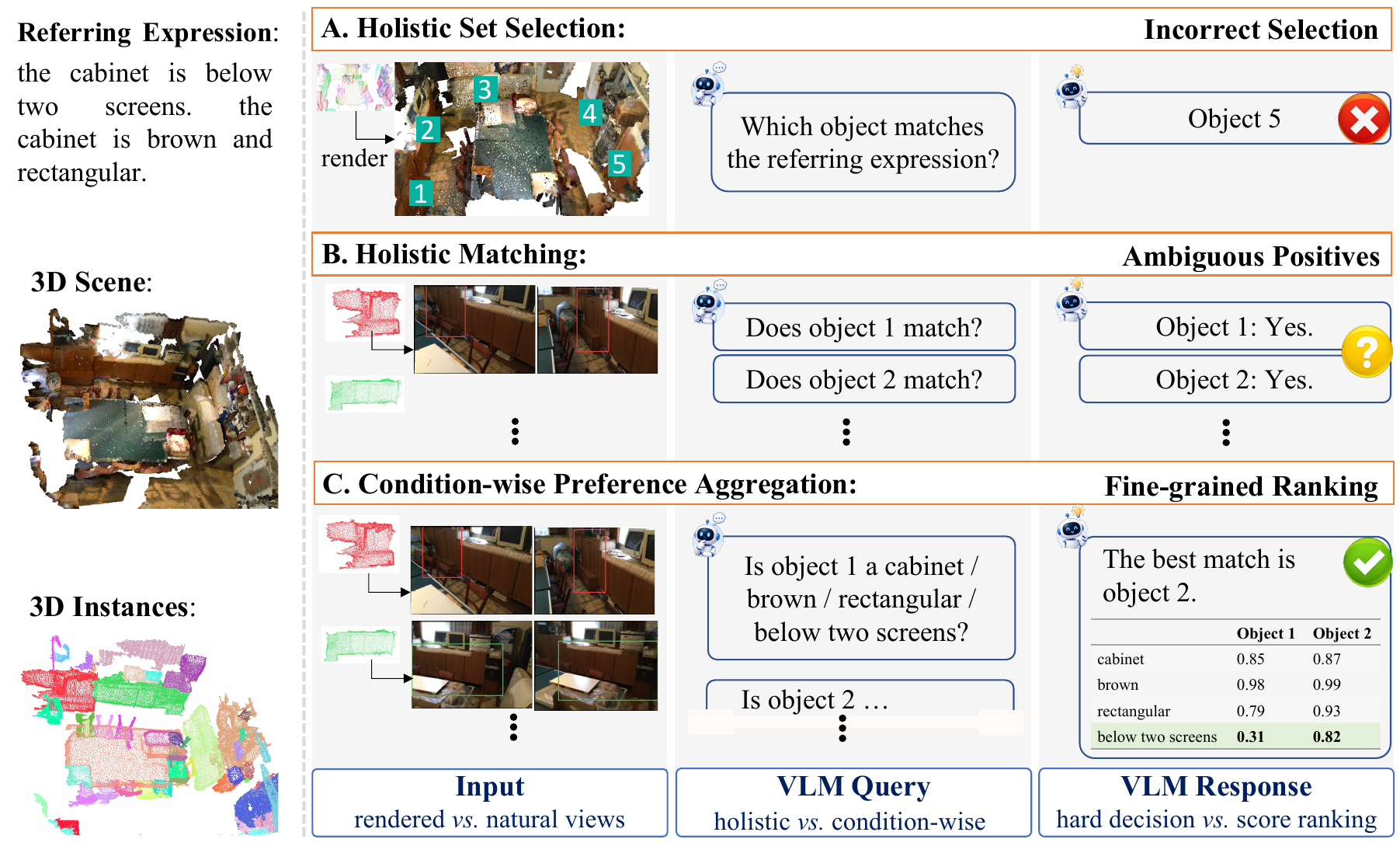}

\vspace{-2mm}
\caption{\textbf{Decision interfaces for training-free 3D grounding with 2D VLMs.}
Holistic set selection makes one decision over a rendered candidate set, and holistic matching scores each candidate with one overall match judgment.
QGround instead treats grounding as condition-wise evidence aggregation: the VLM reads object-centric views, evaluates explicit conditions separately, and turns condition-level preferences into the final candidate ranking.
}
\vspace{-1mm}
\label{fig:intro_compare}
\end{figure}

Using 2D vision-language models (VLMs) for 3D grounding raises a decision-formulation problem.
A 2D VLM can provide strong image-level visual-semantic evidence, but 3D grounding requires deciding which object in a 3D scene matches the referring expression.
This decision is difficult in cluttered scenes, where multiple objects may share the same category, attributes, or spatial context.
The central question is therefore how evidence from a 2D VLM should be organized, compared, and converted into a reliable 3D grounding decision.

\noindent \textbf{Existing formulations use an overly holistic decision abstraction.}
Existing formulations typically answer this question with holistic decisions.
SeeGround~\cite{li2025seeground}, for example, renders a candidate set and asks the VLM to select one object in a single step.
A natural candidate-wise baseline keeps candidates separate, but still asks for one global match judgment per candidate.
These interfaces are simple, but they ask the VLM for the final decision before making the supporting evidence explicit.
This is fragile in cluttered scenes: a distractor may share the target category, match a salient attribute, or satisfy part of the spatial context.
As illustrated in Fig.~\ref{fig:intro_compare}, one-shot set selection entangles visual grounding with ID selection over a rendered candidate set, while holistic matching can give the same outcome to candidates supported by different cues.
In both cases, the VLM's fine-grained judgments are not organized as comparable evidence across candidates.
The missing layer is a decision interface that reads this evidence before the final ranking is made.

\noindent \textbf{QGround reformulates grounding as condition-wise evidence aggregation.}
QGround builds this evidence layer through three design rules.
(1) \textit{Natural inputs}: the model should read visual evidence that stays close to its native input distribution, rather than rendered candidate sets designed for one-shot selection.
(2) \textit{Condition-wise verification}: evidence should be read condition by condition, so salient but incomplete cues do not dominate the entire grounding decision.
(3) \textit{Preference reading}: the model output should be used as evidence of support and preference, rather than treated as a hard grounding decision taken directly from next-token prediction.
QGround instantiates these rules by verifying each candidate from selected object-centric views, decomposing the referring expression into category, attribute, and relational conditions, and reading candidate preference from the resulting pattern of support and rejection.
As shown in Fig.~\ref{fig:intro_compare}, this changes both the decision unit and the model interface: grounding becomes condition-wise preference aggregation over candidates, yielding a more interpretable decision process.

\noindent\textbf{Contributions.}
In summary, our main contributions are as follows:
\begin{itemize}[leftmargin=*, itemsep=2pt, topsep=2pt]
    \item We reformulate training-free 3D grounding with 2D VLMs from holistic decision making into candidate-wise evidence aggregation, where grounding is decided by comparable support across visual and relational cues.
    \item We introduce \textit{QGround}, an instantiation of this reformulation built on three design rules: natural inputs, condition-wise verification, and preference reading.
    \item We demonstrate that \textit{QGround} achieves state-of-the-art performance on ScanRefer and Nr3D, and provide analyses showing how the reformulation improves decision interpretability.
\end{itemize}

\section{Related Work}
\label{sec:related_work}

\textbf{3D Visual Grounding.}
3D visual grounding aims to localize a target object in a 3D scene from a natural-language description.
Most existing methods learn this ability from task-specific 3D-language supervision.
\emph{3D-based methods} operate directly on point clouds, voxels, or object proposals and learn joint 3D-language representations from annotated data.
Early supervised methods such as ScanRefer~\cite{chen2020scanrefer} and ReferIt3DNet~\cite{achlioptas2020referit3d} encode geometry and language jointly, while later transformer- or graph-based designs (\eg, 3DVG-T~\cite{zhao20213dvg}, TransRefer3D~\cite{he2021transrefer3d}, TGNN~\cite{huang2021text}, BUTD-DETR~\cite{jain2022bottom}) further improve relation modeling and spatial reasoning.
To reduce annotation cost, weakly supervised methods such as WS-3DVG~\cite{wang2023distilling} and 3DWG~\cite{li20253dwg} exploit weaker scene-level signals, but they still require task-specific 3D-language learning.
In contrast, our setting is training-free: pretrained 2D VLMs provide semantic evidence, and the central question is how to convert that evidence into a reliable 3D grounding decision.

\noindent
\textbf{Training-Free 3D Grounding with 2D VLMs.}
Training-free methods use pretrained foundation models to interpret referring expressions and reason about objects in 3D scenes.
LLM-Grounder, ZSVG3D, and LaSP translate language into tool calls or executable spatial reasoning over 3D objects~\cite{yang2024llm,zsvg3d,mi2025language}.
VLM-based methods focus on constructing visual inputs that expose relevant scene evidence: VLM-Grounder uses stitched image sequences~\cite{vlmgrounder}, SeeGround combines query-aligned rendered views with spatial text~\cite{li2025seeground}, SeqVLM constructs proposal-guided multi-view image inputs~\cite{lin2025seqvlm}, and SPAZER integrates rendered scene views and retrieved images in a progressive agent pipeline~\cite{jin2025spazer}.
These designs improve the coverage and organization of visual evidence, while typically leaving the final target selection to the VLM or agent's joint interpretation of the referring expression.
Even when attributes and relations are parsed explicitly, they are generally supplied together to the grounding step, so their individual support or rejection of each candidate remains implicit in the final judgment.
This distinction matters when same-category distractors satisfy some conditions but violate others: a holistic judgment can favor a salient partial match without preserving the evidence needed to distinguish it from the target.
QGround makes this evidence explicit by verifying each candidate condition by condition and aggregating the resulting signed preferences into the final ranking.

\noindent
\textbf{Foundation Models for 3D Scene Understanding.}
The use of pretrained foundation models in 3D extends beyond grounding.
One direction transfers 2D visual priors into 3D perception, either by distilling image-based semantics into point-cloud models or by aligning 3D representations with open-vocabulary image-language features~\cite{yan20222dpass,peng2023openscene,he2024unim,wang2024open,xu2025visual,wu2024unidseg}.
These methods support 3D semantic segmentation, open-vocabulary perception, and cross-domain generalization through dense semantic representations.
Another direction builds 3D multimodal LLMs for broader scene reasoning, including 3D question answering, captioning, planning, and general 3D-language interaction~\cite{hong20233d,fu2024scene,zheng2025video,huang2025fast3d}.
Such models learn interfaces between 3D scenes and language for a broad range of scene-understanding tasks.

\noindent
\textbf{Closely Related Ideas.}
Related studies have explored structured language processing and VLM-based scoring across grounding and image--text evaluation tasks.
ViewSRD~\cite{huang2025viewsrd} decomposes multi-anchor descriptions to learn textual--scene representations for supervised 3D grounding, while VLM-Grounder~\cite{vlmgrounder} extracts attributes and conditions to guide agent-based view and instance selection.
In other tasks, VQAScore~\cite{lin2024vqascore} uses positive-answer probabilities to evaluate image--text alignment in text-to-visual generation, and True/False Verification~\cite{liu2025truefalse} judges each 2D box against a complete referring expression.
In these works, decomposition supports representation learning or agent guidance, while evaluation and matching remain holistic.
QGround instead makes condition-wise verification the basis of the grounding decision: each candidate's signed preferences are aggregated across conditions to determine the final 3D candidate ranking.

\section{Method}
\label{sec:method}

\subsection{Grounding as Candidate Disambiguation}
The formulation asks how evidence from a 2D VLM should rank a set of 3D object candidates, obtained from an off-the-shelf 3D proposal method, against the referring expression.
Formally, given a referring expression $\mathcal{T}$ and candidates $\mathcal{O}=\{o_1,\ldots,o_N\}$, the goal is to assign each candidate a grounding score $\mathrm{Score}(o_i,\mathcal{T})$ and select the one with the strongest support:
\begin{equation}
\hat{o} = \arg\max_{o_i \in \mathcal{O}} \mathrm{Score}(o_i, \mathcal{T}).
\end{equation}

The key design choice is what this score represents.
QGround treats it as accumulated evidence for how a candidate satisfies the referring expression, rather than a holistic match response.
This yields three rules for the decision interface: use object-centric evidence close to the 2D VLM's native image distribution, verify explicit conditions instead of one holistic judgment, and read token preferences instead of a hard decision.

\subsection{Object-Centric Visual Evidence}
Object-centric evidence defines the visual interface between a 3D candidate and the 2D VLM.
QGround uses object-centric evidence from natural scene views as the shared visual evidence for later verification.
For each candidate $o_i$, QGround projects its points into each view and ranks the views by how many candidate points remain visible:
\begin{equation}
\mathrm{Vis}(o_i, v_k) =
\frac{n_{\text{visible}}}{n_{\text{total}}},
\end{equation}
where $n_{\text{visible}}$ counts candidate points that project into the image and remain unoccluded under the view depth ordering, and $n_{\text{total}}$ is the total number of points in $o_i$.
The top-$K$ views with the highest visibility score are used as the evidence for $o_i$, and the candidate region is highlighted in each selected view to center the verification on the intended object while preserving the surrounding scene context.

\begin{figure*}[t]
\centering
\includegraphics[width=0.98\textwidth]{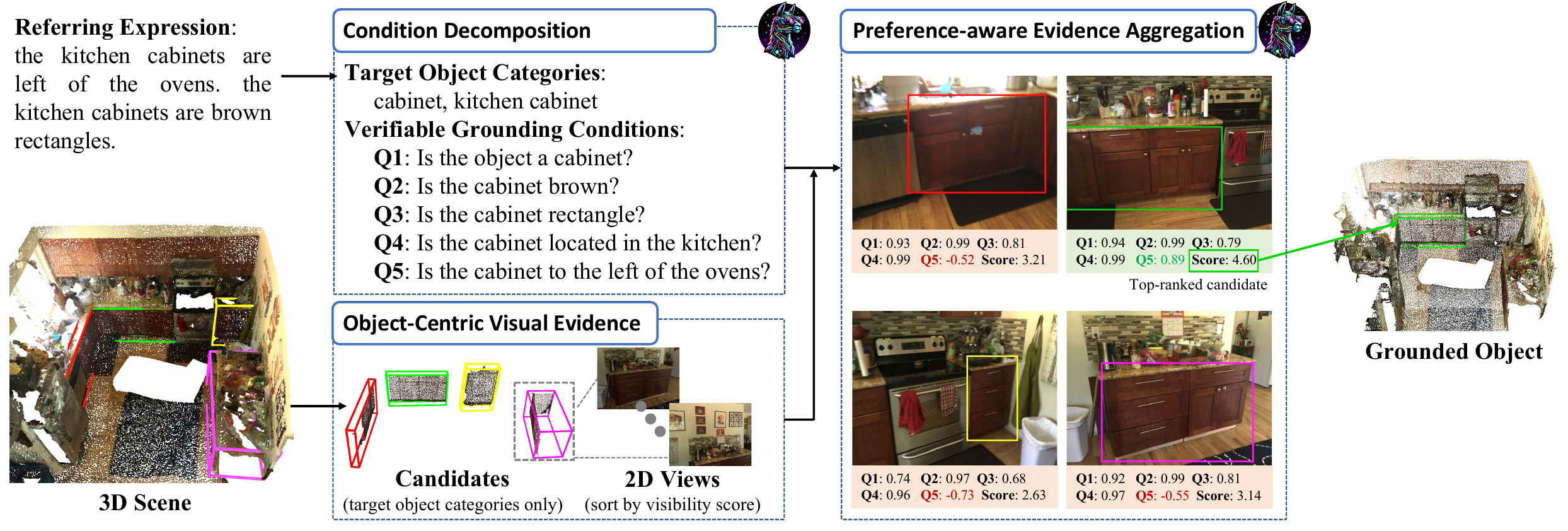}
 \vspace{-2mm}
\caption{
\textbf{QGround framework.}
QGround turns a referring expression into explicit grounding conditions, verifies each 3D candidate from object-centric natural views, and reads condition-level preferences from a 2D VLM.
These preferences are aggregated into a fine-grained candidate ranking for the final grounding decision.
}
\vspace{-2mm}
\label{fig:framework}
\end{figure*}

\subsection{Condition Decomposition}
Condition decomposition makes the verifiable cues in a referring expression explicit.
This allows each candidate to be evaluated by how well it satisfies the evidence in the expression.
QGround rewrites a referring expression $\mathcal{T}$ as
\begin{equation}
\mathcal{T} \;\rightarrow\; \big(c,\mathcal{Q}\big), \qquad
\mathcal{Q}=\{q_1,\ldots,q_M\},
\end{equation}
where $c$ is the target category and each question $q_j$ isolates one verifiable grounding condition, such as visual attributes, scene context, or spatial relations.
These questions are used as explicit checks over visual evidence, not as free-form reasoning traces.

Category filtering and condition scoring serve different purposes.
The category constraint narrows the search space to the correct semantic type before fine-grained verification.
To account for open-vocabulary variation, we expand the target category into a small set of closely related labels $\mathcal{C}$ and keep only candidates whose predicted labels fall into $\mathcal{C}$.
Filtering only determines which candidates enter verification; the final ranking is determined by condition-level evidence.
This gives the refined decision form
\begin{equation}
\hat{o} = \arg\max_{o_i:\, c_i \in \mathcal{C}} \sum_{j=1}^{M} \mathrm{Score}(o_i, q_j).
\end{equation}
For example, the expression \textit{``The kitchen cabinets are left of the ovens. The cabinets are brown rectangles''} yields a category constraint centered on \textit{cabinet}, together with verifiable grounding conditions covering appearance (\textit{brown}, \textit{rectangular}), scene context (\textit{in the kitchen}), and spatial relation (\textit{left of the ovens}).

\subsection{Preference-Aware Evidence Aggregation}
Condition-wise verification should preserve how strongly the VLM supports or rejects each condition.
A hard answer loses this ranking signal: two candidates can receive the same positive decision even when one is much better supported by the visual evidence.
QGround therefore reads the VLM's token preference as condition-level evidence, rather than using the generated token as the decision itself.

For each question $q_j$, let $\mathcal{V}_{\text{yes}}$ and $\mathcal{V}_{\text{no}}$ denote small verbalizer sets for yes and no.
After the VLM processes the candidate views and the question, the next-token distribution at the answer position gives the model's support for possible responses.
The support for each side is obtained by summing the probabilities of its verbalizer tokens:
\begin{equation}
p_{\text{yes}}(o_i, q_j) = \sum_{v \in \mathcal{V}_{\text{yes}}} p(v \mid o_i, q_j), \qquad
p_{\text{no}}(o_i, q_j) = \sum_{v \in \mathcal{V}_{\text{no}}} p(v \mid o_i, q_j)
\end{equation}
where $p(v \mid o_i, q_j)$ is the probability assigned to token $v$ at the answer position.
The condition then contributes the signed preference
\begin{equation}
\mathrm{Score}(o_i, q_j) = p_{\text{yes}}(o_i, q_j) - p_{\text{no}}(o_i, q_j).
\end{equation}
The signed preferences are summed over the shared set of conditions to rank candidates.
Equal weighting requires no task-specific fitting.
The score difference between two candidates then accumulates their condition-level evidence margins, so the ranking reflects their relative support and rejection across conditions.
The aggregate score serves as ranking evidence rather than a calibrated probability.
Table~\ref{tab:supp_aggregation} compares equal summation with alternative aggregation strategies.

\section{Experiments}
\label{sec:exp}

\subsection{Experimental Settings}
\textbf{Datasets}. 
We evaluate QGround on two widely used 3D visual grounding benchmarks. \textit{ScanRefer}~\cite{chen2020scanrefer} contains over 51K free-form descriptions grounded in 800 ScanNet scenes, and is evaluated on \textit{Unique} queries whose target category appears once in the scene and \textit{Multiple} queries with same-category distractors. \textit{Nr3D}~\cite{achlioptas2020referit3d}, a subset of ReferIt3D, contains human-written queries collected from interactive reference games, with annotations for difficulty (\textit{Easy} vs.\ \textit{Hard}) and perspective sensitivity (\textit{View-Independent} vs.\ \textit{View-Dependent}).

\noindent
\textbf{Metrics}. 
For ScanRefer, we report Acc@0.25 and Acc@0.5 following the standard evaluation protocol. For Nr3D, we report exact instance-level accuracy, since all ground-truth objects in each scene are included in the candidate set.

\noindent
\textbf{Implementation}. 
QGround is evaluated with LLaVA-OV-7B, LLaVA-OV-72B~\cite{li2024llava}, and Qwen2-VL-72B~\cite{qwen2-vl}. The two LLaVA-OV models assess scaling with model size, while Qwen2-VL-72B enables a backbone-matched comparison with SeeGround. Each reported backbone is used for the full pipeline, including condition decomposition and preference-aware verification. Unless otherwise noted, ablations and analyses use LLaVA-OV-7B. All experiments are training-free, with no task-specific fine-tuning. For ScanRefer, 3D candidates are generated by Mask3D~\cite{schult2022mask3d}; for Nr3D, the standard ground-truth-object candidate setting is used. For each candidate, QGround selects the top-$K=3$ views by the visibility score defined in Sec.~\ref{sec:method}.

To keep query parsing consistent with prior work, condition decomposition adopts the initial structured parsing instructions of VLM-Grounder~\cite{vlmgrounder} for extracting the target class, attributes, and grounding conditions. Each parsed condition is then converted into a binary question for candidate verification. For efficient candidate-wise verification, one candidate's visual evidence and all verifiable grounding conditions are processed in a single forward pass, with each condition realized as a separate question block and one preference score read at its corresponding answer position. Masked attention prevents cross-condition interference: the answer position for condition $q_j$ can attend only to the visual tokens and the tokens of $q_j$. The preference score uses the aggregated probabilities of a \textit{yes} token set \{\texttt{"YES"}, \texttt{"Yes"}, \texttt{"yes"}, \texttt{" YES"}, \texttt{" Yes"}, \texttt{" yes"}, \texttt{"Y"}, \texttt{" Y"}\} and a \textit{no} token set \{\texttt{"NO"}, \texttt{"No"}, \texttt{"no"}, \texttt{" NO"}, \texttt{" No"}, \texttt{" no"}, \texttt{"N"}, \texttt{" N"}\}. On ScanRefer, the final score sums the category-verification score and the condition-verification scores; on Nr3D, category verification is omitted because ground-truth object categories are available. The exact prompts are provided in Supplementary Section~\ref{suppsec_prompts}.

\begin{table*}[!t]
    \centering
    \caption{\textbf{3D grounding results on the \textit{ScanRefer}~\cite{chen2020scanrefer} validation set.} Gray shading indicates results evaluated on 250 selected samples. \textbf{Bold} indicates the best training-free result.}
    \resizebox{\linewidth}{!}{
    \begin{tabular}{r|c|c|cc|cc|cc}
        \toprule 
        \multirow{2}{*}{\textbf{Method}} & \multirow{2}{*}{\textbf{Supervision}} & \multirow{2}{*}{\textbf{Agent}} & \multicolumn{2}{c|}{\textbf{Unique}} & \multicolumn{2}{c|}{\textbf{Multiple}} & \multicolumn{2}{c}{\textbf{Overall}} 
        \\
        & & & \textbf{Acc@$\mathbf{0.25}$} & \textbf{Acc@$\mathbf{0.5}$} & \textbf{Acc@$\mathbf{0.25}$} & \textbf{Acc@$\mathbf{0.5}$} & \textbf{Acc@$\mathbf{0.25}$} & \textbf{Acc@$\mathbf{0.5}$} 
        \\
        \midrule\midrule
        ScanRefer \cite{chen2020scanrefer} & Fully & - & $67.6$ & $46.2$ & $32.1$ & $21.3$ & $39.0$ & $26.1$
        \\
        3DVG-T \cite{zhao20213dvg} & Fully & - & $77.2$ & $58.5$ & $38.4$ & $28.7$ & $45.9$ & $34.5$ 
        \\
        BUTD-DETR \cite{jain2022bottom} & Fully & - & $84.2$ & $66.3$ & $46.6$ & $35.1$ & $52.2$ & $39.8$
        \\
        3D-VisTA \cite{3dvista} & Fully & - & $81.6$ & $75.1$ & $43.7$ & $39.1$  & $50.6$ &   $45.8$ 
        \\
        ConcreteNet \cite{concretenet} & Fully & - & $86.4$ & $82.1$ & $42.4$ & $38.4$  & $50.6$ &   $46.5$ 
        \\
        \midrule
        {SeeGround} \cite{li2025seeground} & Training-Free & Qwen2-VL-72b & ${75.7}$ & ${68.9}$ & $34.0$ & $30.0$ & $44.1$ & ${39.4}$
        \\
        ZSVG3D \cite{zsvg3d} & Training-Free & GPT-4 turbo & $63.8$ & $58.4$ & $27.7$ & $24.6$ & $36.4$ & $32.7$
        \\
        \rowcolor{gray!20}
        VLM-Grounder \cite{vlmgrounder} & Training-Free & GPT-4V & $66.0$ & $29.8$ & $48.3$ & ${33.5}$ & $51.6$ & $32.8$
        \\
        \rowcolor{gray!20}
        SeqVLM \cite{lin2025seqvlm}   & Training-Free    & Doubao-1.5-pro  &$77.3$ &$72.7$ &$47.8$ &$41.3$ &$55.6$ &$49.6$
        \\
        \rowcolor{gray!20}
        SPAZER \cite{jin2025spazer}   & Training-Free    & GPT-4o    &$80.9$ &$72.3$ &$\mathbf{51.7}$ &$43.4$ &$57.2$ &$48.8$
        \\
        \midrule
        {QGround (Ours)} & Training-Free & Qwen2-VL-72B & $78.6$ & $72.0$ & $46.6$ & $41.4$ & $52.8$ & $47.3$
        \\
        {QGround (Ours)} & Training-Free & LLaVA-OV-7b & $79.7$ & $74.3$ & $47.9$ & $42.9$ & $54.1$ & $49.0$
        \\
        {QGround (Ours)} & Training-Free & LLaVA-OV-72b & $\mathbf{83.0}$ & $\mathbf{77.6}$ & $51.6$ & $\mathbf{46.0}$ & $\mathbf{57.7}$ & $\mathbf{52.2}$
        \\
        \bottomrule
    \end{tabular}}
    \label{tab:scanrefer}
\end{table*}

\subsection{Main Results}

\noindent
\textbf{Results on ScanRefer}.
Table~\ref{tab:scanrefer} demonstrates the effectiveness of QGround's condition-wise verification for ScanRefer grounding. The clearest comparison is with SeeGround~\cite{li2025seeground}: both use Qwen2-VL-72B and Mask3D proposals, but SeeGround makes a holistic selection over rendered candidates. Under this matched setting, QGround reaches 52.8\%/47.3\% overall Acc@0.25/Acc@0.5, improving over SeeGround by 8.7/7.9 percentage points. These gains support ranking candidates by their aggregated condition-level evidence rather than relying on a holistic selection. The gains also extend to the \textit{Multiple} split, where same-category distractors make grounding a disambiguation problem: QGround with LLaVA-OV-7B exceeds SeeGround by 13.9/12.9 percentage points, despite using a smaller backbone.
Finally, replacing the 7B VLM with LLaVA-OV-72B raises the overall result to 57.7\%/52.2\%, the best overall training-free performance in the table. This scaling trend suggests that the formulation provides a direct path for converting stronger 2D VLM judgments into better 3D grounding decisions.

\noindent
\textbf{Results on Nr3D}.
Table~\ref{tab:tab2} reports results on Nr3D, where grounding is performed over ground-truth object candidates. With proposal recall excluded, this setting directly tests whether the 2D VLM can rank the correct object from language-conditioned evidence. QGround with LLaVA-OV-7B reaches 59.1\% overall accuracy, already surpassing SeeGround and recent training-free methods such as VLM-Grounder and SeqVLM. Scaling the same formulation to LLaVA-OV-72B further improves the overall result to 64.7\%, giving the best training-free overall accuracy.

\begin{table}[t]
    \centering
    \caption{\textbf{3D grounding results on the \textit{Nr3D}~\cite{achlioptas2020referit3d} validation set.} Gray shading indicates results evaluated on 250 selected samples. \textbf{Bold} indicates the best training-free result.}
    \resizebox{\linewidth}{!}{
    \begin{tabular}{r|c|c|cc|cc|c}
        \toprule
        \multirow{2}{*}{\textbf{Method}} & \multirow{2}{*}{\textbf{Supervision}} & \multirow{2}{*}{\textbf{Agent}} & \multicolumn{2}{c|}{\textbf{Difficulty}} & \multicolumn{2}{c|}{\textbf{Viewpoint}} & \multirow{2}{*}{\textbf{Overall}} \\
        & & & \textbf{Easy} & \textbf{Hard} & \textbf{Dep.} & \textbf{Indep.} & \\
        \midrule\midrule
        ReferIt3DNet \cite{achlioptas2020referit3d} & Fully & - & 43.6 & 27.9 & 32.5 & 37.1 & 35.6 \\
        3DVG-T \cite{zhao20213dvg} & Fully & - & 48.5 & 34.8 & 34.8 & 43.7 & 40.8 \\
        BUTD-DETR \cite{jain2022bottom} & Fully & - & 60.7 & 48.4 & 46.0 & 58.0 & 54.6 \\
        ViL3DRel \cite{Chen2022vil3dref} & Fully & - & 70.2 & 57.4 & 62.0 & 64.5 & 64.4 \\
        \midrule
        ZSVG3D \cite{zsvg3d}   & Training-Free     & GPT-4 turbo   &46.5 &31.7 &36.8 &40.0 &39.0\\
        SeeGround \cite{li2025seeground} & Training-Free & Qwen2-VL-72B & 54.5 & 38.3 & 42.3 & 48.2 & 46.1 \\
        \rowcolor{gray!20}
        VLM-Grounder \cite{vlmgrounder}  & Training-Free & GPT-4V      &55.2 &39.5 &45.8 &49.4 &48.0\\
        \rowcolor{gray!20}
        SeqVLM \cite{lin2025seqvlm}    & Training-Free      & Doubao-1.5-pro  &58.1 &47.4 &51.0 &54.5 &53.2\\
        \rowcolor{gray!20}
        SPAZER \cite{jin2025spazer}     & Training-Free        & GPT-4o       &68.0 &\textbf{58.8} &\textbf{59.9} &66.2 &63.8\\
        \midrule
        QGround (Ours) & Training-Free & LLaVA-OV-7B & 69.0 & 49.6 & 50.7 & 63.3 & 59.1 \\
        QGround (Ours) & Training-Free & LLaVA-OV-72B & \textbf{73.6} & 56.2 & 57.6 & \textbf{68.2} & \textbf{64.7} \\
        \bottomrule
    \end{tabular}}
    \label{tab:tab2}
\end{table}

\begin{figure*}[t]
\centering
\includegraphics[width=0.95\textwidth]{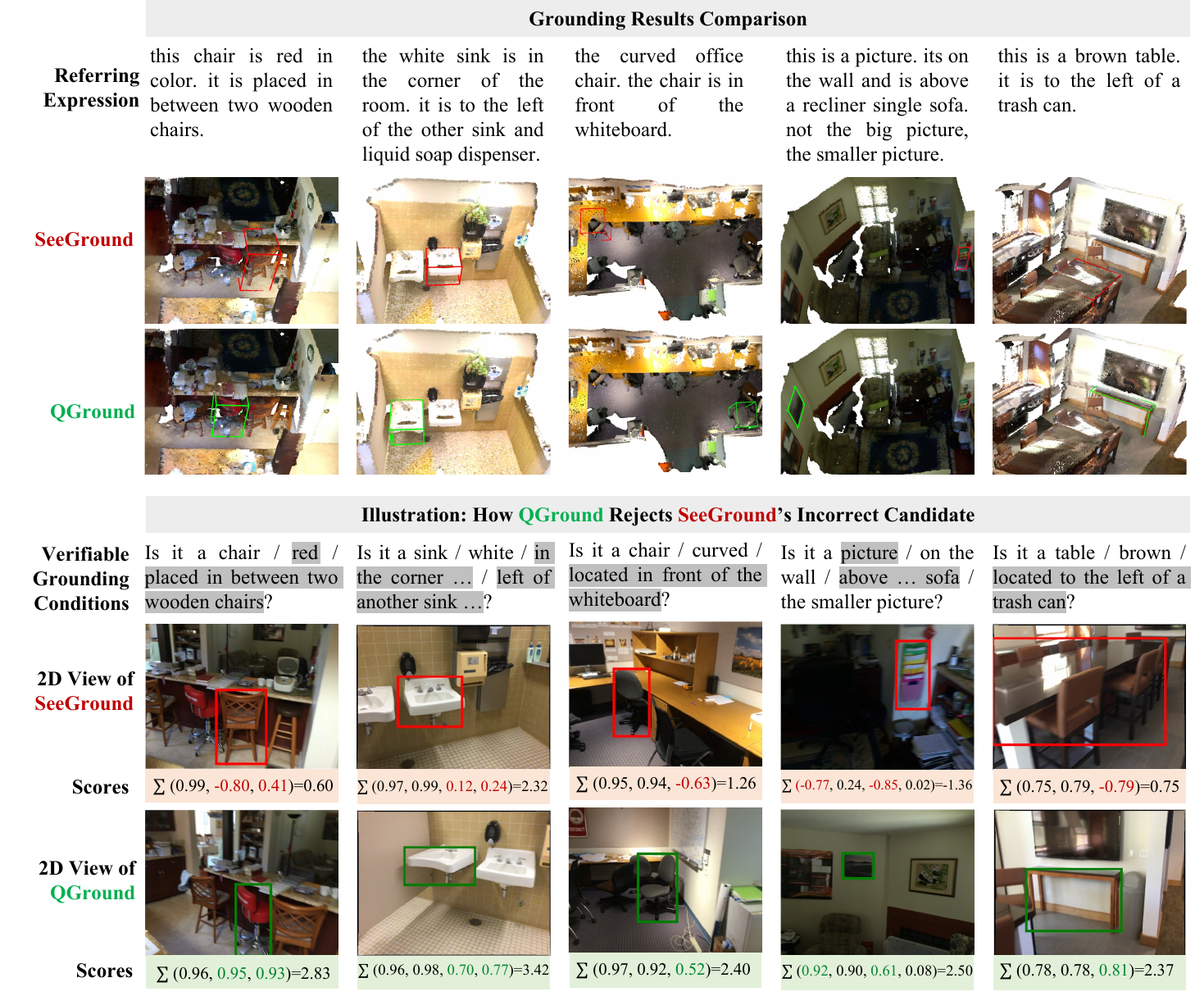}
\caption{
\textbf{Qualitative comparison with condition-wise verification.}
The top rows compare the final grounding results of SeeGround and QGround.
The bottom rows expose QGround's condition-level evidence: each candidate is checked against decomposed conditions, and the resulting preferences show why distractors are rejected before the final ranking is formed.
}
\vspace{-3mm}
\label{fig:comp_sota}
\end{figure*}

\noindent
\textbf{Qualitative comparison.}
Figure~\ref{fig:comp_sota} compares QGround with SeeGround~\cite{li2025seeground} on challenging ScanRefer examples under the same Mask3D~\cite{schult2022mask3d} candidate set.
Using the same proposals allows the examples to illustrate how the two methods select targets from a shared candidate set.
For each case, QGround breaks the description into explicit conditions, reads the VLM's preference for each condition, and aggregates the resulting evidence into the final ranking.
The condition-level scores identify the attributes and relations that support the target or reject distractors.
More results are provided in Supplementary Section~\ref{suppsec_visual}.

\subsection{Ablation Study}
\label{ssec:ablation}

\noindent
\textbf{Ablation on the design rules.}
Table~\ref{tab:ablation_rules} starts from the most direct candidate-wise baseline: each candidate is observed through native object-centric evidence, but the VLM still makes one holistic match judgment. Adding condition-wise verification improves the overall result by 9.3/8.2 points, while preference-aware scoring gives a similar gain of 8.7/7.9 points. These two decision rules address different failures: condition-wise verification preserves cue-level evidence, and preference reading makes hard outcomes comparable. They are strongest together on \textit{Multiple} scenes (+15.0/+13.2 points), where the target must be separated from same-category distractors. The native-input rule is tested by replacing native images with rendered inputs under the same aggregation design; the 10.7/10.2-point drop shows that evidence aggregation depends on whether the VLM receives images close to its expected input distribution.
Supplementary Fig.~\ref{fig:tie_subqs} shows that preference reading breaks ties among candidates with the same hard condition pattern.

\begin{table}[t]
\centering
\caption{\textbf{Ablation on the three design rules of QGround.}
The baseline keeps the native input but uses holistic matching. The last row replaces the native input with rendered images while keeping the other two rules enabled. ``\textcolor{red}{+}''/``\textcolor{blue}{-}'' denote change relative to the baseline/QGround.}
\label{tab:ablation_rules}
\footnotesize
\setlength{\tabcolsep}{4.0pt}
\begin{tabular*}{\linewidth}{@{\extracolsep{\fill}}lccc|cc|cc|cc}
\toprule
\multirow{2}{*}{\textbf{Variant}}
& \multirow{2}{*}{\shortstack{\textbf{Native} \\ \textbf{input}}}
& \multirow{2}{*}{\shortstack{\textbf{Cond.-} \\ \textbf{wise}}}
& \multirow{2}{*}{\shortstack{\textbf{Pref.-} \\ \textbf{aware}}}
& \multicolumn{2}{c|}{\textbf{Unique}}
& \multicolumn{2}{c|}{\textbf{Multiple}}
& \multicolumn{2}{c}{\textbf{Overall}} \\
& & &
& \textbf{Acc@0.25}
& \textbf{Acc@0.5}
& \textbf{Acc@0.25}
& \textbf{Acc@0.5}
& \textbf{Acc@0.25}
& \textbf{Acc@0.5} \\
\midrule
Baseline
& \checkmark
& 
& 
& 68.2
& 63.7
& 32.9
& 29.7
& 39.8
& 36.3 \\
 +Cond
& \checkmark
& \checkmark
& 
& 77.2\textsuperscript{\textcolor{red}{+9.0}}
& 72.0\textsuperscript{\textcolor{red}{+8.3}}
& 42.3\textsuperscript{\textcolor{red}{+9.4}}
& 37.9\textsuperscript{\textcolor{red}{+8.2}}
& 49.1\textsuperscript{\textcolor{red}{+9.3}}
& 44.5\textsuperscript{\textcolor{red}{+8.2}} \\
 +Pref
& \checkmark
& 
& \checkmark
& 75.0\textsuperscript{\textcolor{red}{+6.8}}
& 69.7\textsuperscript{\textcolor{red}{+6.0}}
& 42.2\textsuperscript{\textcolor{red}{+9.3}}
& 38.1\textsuperscript{\textcolor{red}{+8.4}}
& 48.5\textsuperscript{\textcolor{red}{+8.7}}
& 44.2\textsuperscript{\textcolor{red}{+7.9}} \\
\midrule
QGround
& \checkmark
& \checkmark
& \checkmark
& 79.7\textsuperscript{\textcolor{red}{+11.5}}
& 74.3\textsuperscript{\textcolor{red}{+10.6}}
& 47.9\textsuperscript{\textcolor{red}{+15.0}}
& 42.9\textsuperscript{\textcolor{red}{+13.2}}
& 54.1\textsuperscript{\textcolor{red}{+14.3}}
& 49.0\textsuperscript{\textcolor{red}{+12.7}} \\
\multicolumn{4}{l|}{replace input with rendered images}
& 72.4\textsuperscript{\textcolor{blue}{-7.3}}
& 66.5\textsuperscript{\textcolor{blue}{-7.8}}
& 36.4\textsuperscript{\textcolor{blue}{-11.5}}
& 32.1\textsuperscript{\textcolor{blue}{-10.8}}
& 43.4\textsuperscript{\textcolor{blue}{-10.7}}
& 38.8\textsuperscript{\textcolor{blue}{-10.2}} \\
\bottomrule
\end{tabular*}
\end{table}

\noindent
\textbf{Open-vocabulary category filtering.}
The final ablation studies how the open-vocabulary category set $\mathcal{C}$ is constructed before verification. As defined in Sec.~\ref{sec:method}, candidates are retained when their predicted instance label $c_i$ falls into $\mathcal{C}$. The verification scores are fixed from the final QGround pipeline, so the ablation changes only the retained candidate set. Table~\ref{tab:ablation_filtering} compares three constructions of $\mathcal{C}$:
(1) \textit{Exact Match}, where $\mathcal{C}$ contains only the parsed category $c$;
(2) \textit{Fuzzy Match}, where $\mathcal{C}$ is expanded by partial lexical overlap such as ``cabinet'' vs.\ ``kitchen cabinet'';
(3) \textit{Semantic Match}, where $\mathcal{C}$ is expanded with labels that a 2D VLM judges semantically equivalent to $c$.
Semantic matching makes category filtering more robust to open-vocabulary label variation, improving the overall result over exact matching by 4.6/4.0 points.

\begin{table}[t]
\centering
\caption{\textbf{Ablation on category matching strategies.}
Comparison of \textit{Exact Match}, \textit{Fuzzy Match}, and \textit{Semantic Match}.
\textit{Exact Match} keeps only the parsed category label, \textit{Fuzzy Match} allows lexical overlap, and \textit{Semantic Match} expands the category set using 2D VLM judgments. ``\textcolor{red}{+}'' denotes the gain over \textit{Exact Match}.}
\label{tab:ablation_filtering}
\footnotesize
\setlength{\tabcolsep}{4.0pt}
\begin{tabular}{l|cc|cc|cc}
\toprule
\multirow{2}{*}{\textbf{Method}}
& \multicolumn{2}{c|}{\textbf{Unique}}
& \multicolumn{2}{c|}{\textbf{Multiple}}
& \multicolumn{2}{c}{\textbf{Overall}} \\
& \textbf{Acc@0.25}
& \textbf{Acc@0.5}
& \textbf{Acc@0.25}
& \textbf{Acc@0.5}
& \textbf{Acc@0.25}
& \textbf{Acc@0.5} \\
\midrule
Exact Match
& 75.9
& 70.9
& 43.1
& 38.7
& 49.5
& 45.0 \\
Fuzzy Match
& 77.8\textsuperscript{\textcolor{red}{+1.9}}
& 72.3\textsuperscript{\textcolor{red}{+1.4}}
& 45.7\textsuperscript{\textcolor{red}{+2.6}}
& 41.0\textsuperscript{\textcolor{red}{+2.3}}
& 52.0\textsuperscript{\textcolor{red}{+2.5}}
& 47.1\textsuperscript{\textcolor{red}{+2.1}} \\
Semantic Match
& 79.7\textsuperscript{\textcolor{red}{+3.8}}
& 74.3\textsuperscript{\textcolor{red}{+3.4}}
& 47.9\textsuperscript{\textcolor{red}{+4.8}}
& 42.9\textsuperscript{\textcolor{red}{+4.2}}
& 54.1\textsuperscript{\textcolor{red}{+4.6}}
& 49.0\textsuperscript{\textcolor{red}{+4.0}} \\
\bottomrule
\end{tabular}

\end{table}

\subsection{Discussion}
\label{ssec:discussion}
Beyond accuracy, QGround raises practical questions about reasoning control, controllable inference cost, and the bottlenecks that still limit candidate-wise grounding.

\begin{figure}[!htbp]
\centering
\includegraphics[width=\linewidth]{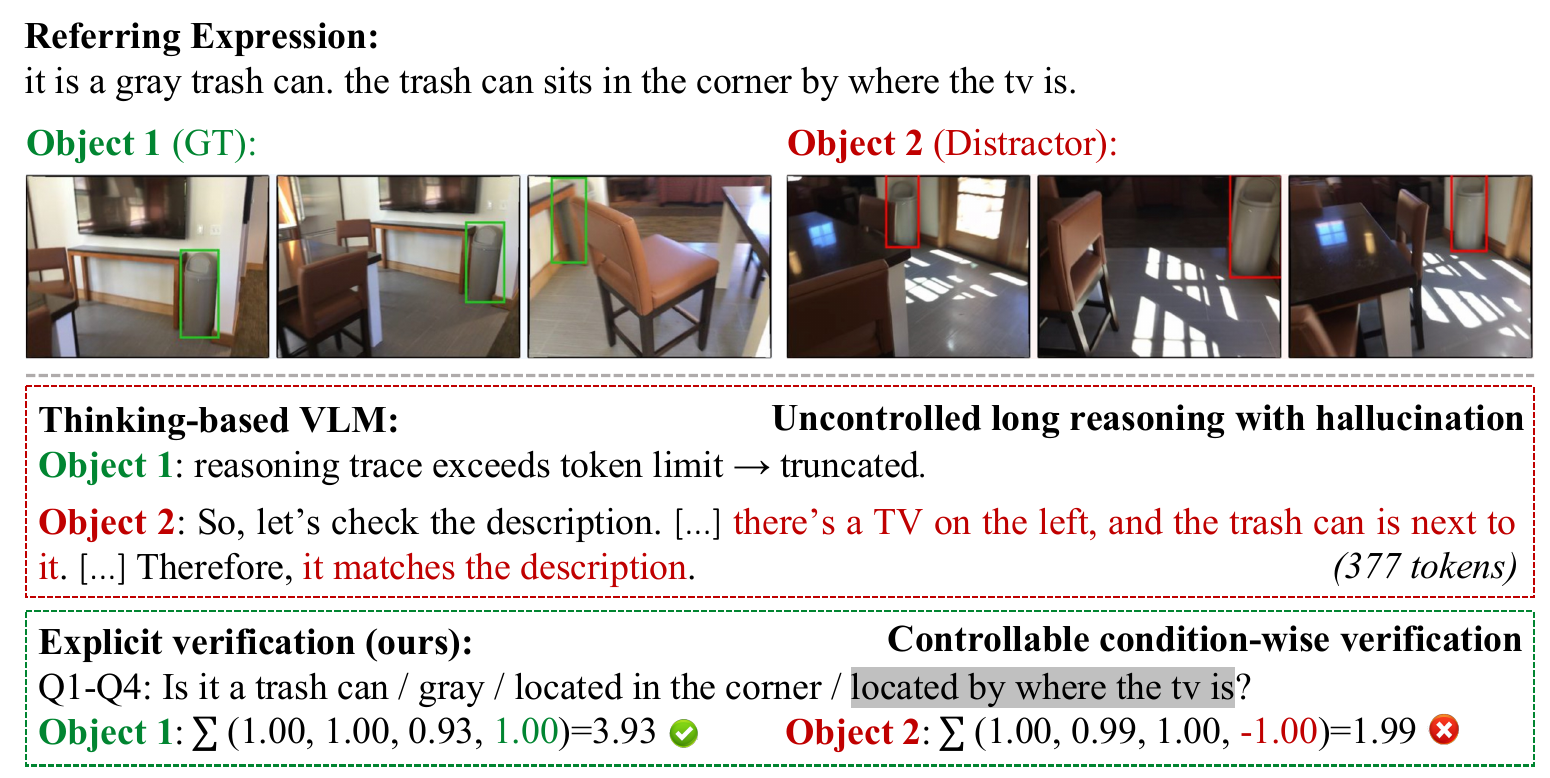}
\caption{
\textbf{Explicit verification provides a more controlled alternative to thinking-based VLM reasoning.}
Given the same candidate evidence, thinking-based reasoning can produce long free-form traces and hallucinated cues, leading the model to favor a distractor.
QGround instead verifies explicit conditions independently and reads condition-level preferences, yielding an inspectable ranking that supports the GT object and rejects the distractor.
}
\label{fig:think_comparison}
\end{figure}

\noindent
\textbf{Explicit verification vs.\ thinking-based VLM reasoning.}
Thinking-based VLMs offer a direct alternative to QGround: the model can generate a reasoning trace before making the grounding decision.
To compare this alternative under a controlled setting, both variants use the same Qwen3-VL model family, with Qwen3-VL-Thinking-8B for free-form thinking and Qwen3-VL-Instruct-8B as the agent in QGround.
The reasoning prompt is provided in Supplementary Section~\ref{suppsec_thinking_prompt}.
Table~\ref{tab:think_comparison} reports QGround's results on the full ScanRefer validation set, reaching 56.6\%/51.2\% overall Acc@0.25/Acc@0.5.
The two approaches differ in how they structure grounding decisions.
(1) \textit{Controlled reasoning.}
Thinking-based grounding leaves the decision inside a long free-form trace, where useful cues can mix with transitional text, irrelevant statements, or hallucinated details.
QGround instead keeps the decision explicit: each condition contributes its own support or rejection signal.
(2) \textit{Lower visual-token cost.}
Thinking-based inference autoregressively generates the reasoning trace while attending to visual tokens.
QGround keeps decomposition text-only and reads candidate preferences from a single masked-attention forward pass.
Figure~\ref{fig:think_comparison} illustrates this difference on a challenging example.

\begin{table}[!htbp]
\centering
\caption{\textbf{Comparison with thinking-based VLM reasoning on the ScanRefer validation set.}
Both methods use the same Qwen3-VL model family. ``\textcolor{red}{+}'' denotes the gain over the thinking-based baseline.}
\label{tab:think_comparison}
\small
\setlength{\tabcolsep}{3.5pt}
\resizebox{\linewidth}{!}{
\begin{tabular}{l|c|cc|cc|cc}
\toprule
\multirow{2}{*}{\textbf{Method}}
& \multirow{2}{*}{\textbf{Agent}}
& \multicolumn{2}{c|}{\textbf{Unique}}
& \multicolumn{2}{c|}{\textbf{Multiple}}
& \multicolumn{2}{c}{\textbf{Overall}} \\
& & \textbf{Acc@0.25} & \textbf{Acc@0.5} & \textbf{Acc@0.25} & \textbf{Acc@0.5} & \textbf{Acc@0.25} & \textbf{Acc@0.5} \\
\midrule
Qwen3-VL-Thinking
& Qwen3-VL-Thinking-8B
& 70.0 & 64.9 & 38.0 & 34.2 & 44.2 & 40.1 \\
QGround
& Qwen3-VL-Instruct-8B
& 82.7\textsuperscript{\textcolor{red}{+12.7}} & 77.2\textsuperscript{\textcolor{red}{+12.3}} & 50.3\textsuperscript{\textcolor{red}{+12.3}} & 45.0\textsuperscript{\textcolor{red}{+10.8}} & 56.6\textsuperscript{\textcolor{red}{+12.4}} & 51.2\textsuperscript{\textcolor{red}{+11.1}} \\
\bottomrule
\end{tabular}
}
\end{table}

\noindent
\textbf{Efficiency analysis.}
Table~\ref{tab:supp_runtime_breakdown} breaks down QGround's inference cost and its controllable knobs.
Timing is measured on 200 queries with LLaVA-OV-7B on an NVIDIA L40 GPU.
Description decomposition and category-set construction are query-level language steps, taking 3.12 and 0.70 seconds, respectively.
Verification is candidate-dependent: with the default $K{=}3$ views, each candidate takes 0.33 seconds as QGround reads answer-token preferences from one VLM forward pass.
Category filtering keeps 8.16 candidates per query on average, giving an average latency of 6.51 seconds.
The variable cost is the number of retained candidates: filtering leaves fewer than 5 candidates for 53.4\% of queries and at least 20 candidates for only 10.5\%.
For this long tail, a top-20 cutoff gives a calculated single-GPU latency of 10.42 seconds with only a 0.21/0.01-point drop in Acc@0.25/Acc@0.5.
Since candidates are verified independently, this verification cost can be divided across GPUs; for example, an ideal four-way parallel verification split would reduce the top-20 verification time from 6.60 seconds to about 1.65 seconds, excluding scheduling and communication overhead; this is an estimate rather than a measured multi-GPU result.
Supplementary Table~\ref{tab:supp_controlled_efficiency} compares SeeGround and QGround under matched backbone and hardware settings.

\begin{table}[!htbp]
\centering
\caption{\textbf{Efficiency analysis on ScanRefer.}
Timing is measured on 200 queries with LLaVA-OV-7B on an NVIDIA L40 GPU. The total uses the average number of retained candidates after filtering.}
\label{tab:supp_runtime_breakdown}
\small
\setlength{\tabcolsep}{4.0pt}
\begin{tabular*}{\linewidth}{@{\extracolsep{\fill}}lcccc}
\toprule
\textbf{Stage} & \textbf{Decomposition} & \textbf{Category Set} & \textbf{Verification} & \textbf{Total} \\
\midrule
\textbf{Time} & 3.12 s / query & 0.70 s / query & 0.33 s / cand. $\times$ 8.16 cand. (avg.) & 6.51 s / query \\
\bottomrule
\end{tabular*}
\end{table}

\noindent
\textbf{Bottleneck: condition-level verification remains imperfect.}
Condition-wise evidence aggregation depends on whether the 2D VLM can reliably verify each decomposed condition.
To isolate errors made by the 2D VLM itself, the ground-truth object is used as the candidate and each decomposed condition is verified independently.
Here, rejecting the GT candidate indicates a condition-level misjudgment.
The rejection rate is low for category conditions (4.3\%), higher for attribute conditions (9.2\%), and highest for relation conditions (23.9\%).
These errors expose a joint limit of the interface: the 2D VLM may misjudge the evidence, and the selected views may not make the relevant evidence sufficiently observable, especially for spatial or object-to-object relations.

\noindent
\textbf{Bottleneck: proposal quality limits the ceiling.}
QGround operates after 3D instance proposals are generated. It can compare and rank candidate objects, but it cannot recover a target that is missing from the proposal set. With Mask3D~\cite{schult2022mask3d} proposals, 72.2\% of ground-truth targets have a candidate with both the correct semantic class and sufficient spatial overlap (IoU $\geq$ 0.5), which forms a proposal-level ceiling for candidate-based grounding.

Supplementary Secs.~\ref{suppsec_ablation}--\ref{suppsec_discussion} provide further ablations and analyses of pipeline bottlenecks and inference cost.

\section{Conclusions}
\label{sec:conclusions}
This paper studies how 2D VLM evidence should be converted into a 3D grounding decision.
The central issue is not only whether the VLM can recognize visual cues, but whether its fine-grained judgments are preserved as comparable evidence across candidates.
QGround addresses this issue by reformulating grounding as condition-wise evidence aggregation: candidates are verified from natural object-centric views, referring expressions are decomposed into explicit conditions, and model preferences are aggregated into the final ranking.
Experiments on ScanRefer and Nr3D show that this formulation improves candidate disambiguation, especially in cluttered scenes with same-category distractors, while providing a more structured and interpretable decision process.
The remaining bottlenecks suggest that stronger 3D proposal generation and more reliable relation verification are complementary to the proposed decision formulation.

\renewcommand{\acksection}{\section*{Acknowledgments}}
\begin{ack}
The authors gratefully acknowledge the support from the DSO research grant awarded by DSO National Laboratories, Singapore. This project is also partially supported by the Ministry of Education, Singapore, under its Tier-1 Academic Research Fund (No. 24-SIS-SMU-040).
\end{ack}

\bibliographystyle{plainnat}

\appendix
\clearpage
\onecolumn
\begin{center}
{\Large \bf Supplementary Material for ``QGround: Condition-Wise Evidence Aggregation for 3D Grounding with 2D VLMs''}
\end{center}
\vspace{0.5em}
\renewcommand{\thesection}{S\arabic{section}} 
\setcounter{section}{0}
\renewcommand{\thetable}{S\arabic{table}} 
\setcounter{table}{0}
\renewcommand{\thefigure}{S\arabic{figure}}
\setcounter{figure}{0}

This supplementary includes: 
\begin{itemize}
    \item Implementation details (Sec.~\ref{suppsec_implementation}), including QGround prompts;
    \item More ablation studies (Sec.~\ref{suppsec_ablation}), covering the decision rules, view count, VLM backbone, condition types, aggregation, and proposal/label quality;
    \item Additional discussion (Sec.~\ref{suppsec_discussion}), covering stage-wise pipeline diagnostics, a matched-backbone efficiency comparison, and details of the thinking-based comparison;
    \item More visualization results (Sec.~\ref{suppsec_visual}), including a full demo of QGround and additional qualitative comparisons with SeeGround.
\end{itemize}

\section{Implementation Details}
\label{suppsec_implementation}
\subsection{QGround Prompts}
\label{suppsec_prompts}
\textbf{{This supplementary is for Section~\ref{sec:method} of the main paper}}.
QGround uses three language-interface prompts: 1) decomposing the referring expression $\mathcal{T}$ into a target category $c$ and verifiable grounding conditions $\mathcal{Q}$; 2) constructing a category set $\mathcal{C}$ from $c$ for open-vocabulary candidate filtering; and 3) reading condition-level preferences for each retained candidate from its object-centric views.
Table~\ref{prompts} provides the corresponding prompt templates.
The initial instructions for parsing the target class, attributes, and grounding conditions are adapted from VLM-Grounder~\cite{vlmgrounder}.
QGround extends the parsed output by turning each grounding condition into an independently verifiable question whose signed evidence contributes directly to candidate ranking.

\newcommand{\tablestyle}[2]{\setlength{\tabcolsep}{#1}\renewcommand{\arraystretch}{#2}\centering\small}

{
\tablestyle{6pt}{1.3}
\LTcapwidth=\textwidth
\begin{longtable}{@{}p{1.0\linewidth}@{}}
\caption{\textbf{Prompts of QGround.} The \textcolor{bluecolor}{\{placeholders\}} denote variables used in the input templates. In particular, \textcolor{bluecolor}{\{View $v^i_k$\}} refers to the view used to verify instance $o_i$.} 
\label{prompts}
\\ \toprule
\textbf{Condition\_Decomposition\_Prompt} \\ \midrule
You are working on a 3D visual grounding task, which involves receiving a query that specifies a particular object by describing its attributes and grounding conditions to uniquely identify the object. Here, attributes refer to the inherent properties of the object, such as category, color, appearance, function, etc. Grounding conditions refer to considerations of other objects or other conditions in the scene, such as location, relative position to other objects, etc. Your tasks are: \\
1. Parse the query and extract the target object category, attributes, and grounding conditions. Each attribute and condition should be returned individually. Sometimes the object's category is not explicitly specified, and you need to deduce it through reasoning. \\
2. Generate a list of verification questions that can be used to verify if an object in object-centric views matches this description. \\
Each verification question should be: \\
- Clear and specific \\
- Answerable with YES/NO by examining the object in views \\
- Focused on one aspect (class, single attribute, or single condition) \\
Your response should be formatted using JSON contained in \texttt{\textasciigrave\textasciigrave\textasciigrave json\textasciigrave\textasciigrave\textasciigrave}. Here are some examples: \\
Input: \\
Query: this is a brown cabinet. it is to the right of a picture. \\
Output: \\
\{ \\
  ``target\_class'': ``cabinet'', \\
  ``attributes'':  [``it's brown''], \\
  ``conditions'': [``it's to the right of a picture''], \\
  ``verification\_questions'': [``Is the object in the red bounding box a cabinet?'', ``Is the cabinet in the red bounding box brown?'', ``Is the cabinet in the red bounding box located to the right of a picture?''] \\
\} \\
\textcolor{bluecolor}{...(two more examples)} \\
Ensure your response adheres strictly to this JSON format, as it will be directly parsed and used. The verification\_questions list should include exactly one question for the target\_class, one question for each attribute, and one question for each condition. \\
Query: \textcolor{bluecolor}{\texttt{\{Description }$\mathcal{T}$\texttt{\}}} 
\\ \midrule \midrule
\textbf{Category\_Set\_Construction\_Prompt} \\ \midrule
You are a strict semantic label matcher. Rule: \\
- Return ``YES'' only if the instance label and target class refer to the SAME physical object type. \\
- Otherwise, return ``NO''. \\
Guidelines: \\
YES examples: \
chair $\leftrightarrow$ chair, shoe $\leftrightarrow$ shoes, cabinet $\leftrightarrow$ kitchen cabinet  \\
NO examples:  \
desk $\neq$ chair, chair $\neq$ table, tv $\neq$ monitor  \\
Output JSON: \{``label'': ``YES'' or ``NO''\} with no extra text.  \\
Query: \\
\textcolor{bluecolor}{\texttt{Target class: \{target\_class }$c$\texttt{\}}} \\
\textcolor{bluecolor}{\texttt{Instance labels: [\{instance\_label }$c_1$\texttt{\}, \{instance\_label }$c_2$\texttt{\}, }$\dots$\texttt{]}}
\\ \midrule  \midrule
\textbf{Preference\_Aware\_Verification\_Prompt} \\ \midrule
You are an assistant for visual grounding and object verification. You will be shown multiple views of the SAME object from different viewpoints, with the object marked by a RED BOUNDING BOX in each view. \\
IMPORTANT: Focus ONLY on the object inside the red bounding box. \\
Your task is to answer verification questions about the marked object. Answer each question separately with YES or NO. \\
Instructions: \\
1. Carefully examine ONLY the object inside the red bounding box across all views. \\
2. Answer EACH question separately with YES or NO. \\
3. For spatial relationship questions, check if the relationships are visible in the views. \\
4. If uncertain about any question, answer NO. \\
Output format: \\
Each question is followed by an answer position, where the YES/NO probabilities are read. \\
Query: \\
\textcolor{bluecolor}{\texttt{<|vision\_start|>}\{View $v^i_k$\}\texttt{<|vision\_end|>}} \quad (repeat for $K$ red-boxed views) \\
\textcolor{bluecolor}{\texttt{...}} \\
\textcolor{bluecolor}{\texttt{Q1: \{verifiable grounding condition $q_1$\}}} \\
\textcolor{bluecolor}{\texttt{Answer:<|im\_end|>\textbackslash n<|im\_start|>assistant\textbackslash n}} (read the answer probability for $q_1$ here) \\
\textcolor{bluecolor}{\texttt{Q2: \{verifiable grounding condition $q_2$\}}} \\
\textcolor{bluecolor}{\texttt{Answer:<|im\_end|>\textbackslash n<|im\_start|>assistant\textbackslash n}} (read the answer probability for $q_2$ here) \\
\textcolor{bluecolor}{$\dots$}
\\ \bottomrule
\end{longtable}
}

\noindent\textbf{Condition\_Decomposition\_Prompt} converts a free-form referring expression $\mathcal{T}$ into the structured form $(c,\mathcal{Q})$ used in the main paper.
The prompt identifies the target category $c$ and extracts verifiable grounding conditions, including object attributes (\eg, color, shape, appearance, function), scene context, and spatial relations to other objects.
Each extracted cue is written as a clear YES/NO question so that candidates can be checked condition by condition.
In QGround, $c$ is used to construct the category set $\mathcal{C}$, while $\mathcal{Q}$ defines the condition-level evidence used for candidate scoring.

\noindent\textbf{Category\_Set\_Construction\_Prompt} expands the parsed target category $c$ into a small set of candidate labels $\mathcal{C}$.
The prompt keeps labels that refer to the same object type as $c$ (\eg, \emph{cabinet} and \emph{kitchen cabinet}) and rejects labels from different object types.
The resulting category set is used only for candidate filtering; final ranking is still determined by condition-level evidence.

\medskip
\noindent\textbf{Preference\_Aware\_Verification\_Prompt} evaluates how well a retained candidate satisfies each condition in $\mathcal{Q}$ from its object-centric views.
The prompt states that the selected $K$ views show the same candidate from different viewpoints and that the candidate is marked by a red bounding box.
Each condition is placed in an independent question block followed by \texttt{Answer:<|im\_end|>\textbackslash n<|im\_start|>assistant\textbackslash n}, so the next-token distribution at this position naturally corresponds to the beginning of the answer.
QGround sums the probabilities of the yes/no verbalizer tokens from this distribution instead of generating and parsing a full response.
This is faster and preserves a continuous preference score for each condition.
This exposes category, attribute, context, and relation cues as separate evidence terms for the final candidate ranking.

\section{More Ablation Studies}
\label{suppsec_ablation}
This section supplements the ablation study in Sec.~\ref{ssec:ablation}.
Unless otherwise specified, ablations are conducted on ScanRefer with LLaVA-OV-7B.

\subsection{Cross-Backbone Analysis of the Decision Rules}

This section examines whether the gains from the decision rules in Table~\ref{tab:ablation_rules} extend to a different VLM backbone.
The same ablation is repeated with Qwen2-VL-7B, keeping the candidate set and native views fixed across the first four variants in Table~\ref{tab:supp_qwen_rules}.
The last variant replaces native views with rendered images while retaining both decision rules.

\begin{table}[H]
\centering
\caption{\textbf{Backbone transfer of the three design rules on ScanRefer.}
All variants use Qwen2-VL-7B. The baseline uses native input with holistic matching; the last row changes only the input to rendered images. ``\textcolor{red}{+}''/``\textcolor{blue}{-}'' denote change relative to the baseline/QGround.}
\label{tab:supp_qwen_rules}
\footnotesize
\setlength{\tabcolsep}{4.0pt}
\begin{tabular*}{\linewidth}{@{\extracolsep{\fill}}lccc|cc|cc|cc}
\toprule
\multirow{2}{*}{\textbf{Variant}}
& \multirow{2}{*}{\shortstack{\textbf{Native} \\ \textbf{input}}}
& \multirow{2}{*}{\shortstack{\textbf{Cond.-} \\ \textbf{wise}}}
& \multirow{2}{*}{\shortstack{\textbf{Pref.-} \\ \textbf{aware}}}
& \multicolumn{2}{c|}{\textbf{Unique}}
& \multicolumn{2}{c|}{\textbf{Multiple}}
& \multicolumn{2}{c}{\textbf{Overall}} \\
& & &
& \textbf{Acc@0.25} & \textbf{Acc@0.5}
& \textbf{Acc@0.25} & \textbf{Acc@0.5}
& \textbf{Acc@0.25} & \textbf{Acc@0.5} \\
\midrule
Baseline & \checkmark & & & 74.3 & 69.2 & 39.1 & 35.0 & 46.0 & 41.6 \\
 +Cond & \checkmark & \checkmark &
& 77.6\textsuperscript{\textcolor{red}{+3.3}}
& 72.1\textsuperscript{\textcolor{red}{+2.9}}
& 41.2\textsuperscript{\textcolor{red}{+2.1}}
& 36.7\textsuperscript{\textcolor{red}{+1.7}}
& 48.2\textsuperscript{\textcolor{red}{+2.2}}
& 43.5\textsuperscript{\textcolor{red}{+1.9}} \\
 +Pref & \checkmark & & \checkmark
& 75.7\textsuperscript{\textcolor{red}{+1.4}}
& 70.1\textsuperscript{\textcolor{red}{+0.9}}
& 44.3\textsuperscript{\textcolor{red}{+5.2}}
& 39.7\textsuperscript{\textcolor{red}{+4.7}}
& 50.4\textsuperscript{\textcolor{red}{+4.4}}
& 45.6\textsuperscript{\textcolor{red}{+4.0}} \\
\midrule
QGround & \checkmark & \checkmark & \checkmark
& 79.7\textsuperscript{\textcolor{red}{+5.4}}
& 73.8\textsuperscript{\textcolor{red}{+4.6}}
& 45.1\textsuperscript{\textcolor{red}{+6.0}}
& 40.4\textsuperscript{\textcolor{red}{+5.4}}
& 51.8\textsuperscript{\textcolor{red}{+5.8}}
& 46.9\textsuperscript{\textcolor{red}{+5.3}} \\
\multicolumn{4}{l|}{replace input with rendered images}
& 70.6\textsuperscript{\textcolor{blue}{-9.1}}
& 65.3\textsuperscript{\textcolor{blue}{-8.5}}
& 34.8\textsuperscript{\textcolor{blue}{-10.3}}
& 30.7\textsuperscript{\textcolor{blue}{-9.7}}
& 41.7\textsuperscript{\textcolor{blue}{-10.1}}
& 37.4\textsuperscript{\textcolor{blue}{-9.5}} \\
\bottomrule
\end{tabular*}
\end{table}

Condition-wise verification improves the baseline by 2.2/1.9 points at Acc@0.25/Acc@0.5, preference-aware scoring improves it by 4.4/4.0 points, and their combination is best at 51.8\%/46.9\%.
Replacing native scene images with rendered inputs reduces this result by 10.1/9.5 points.
The gains differ in magnitude from those with LLaVA-OV-7B, but the ordering is consistent: both decision rules help, their combination is strongest, and native visual evidence remains important.

\subsection{Mechanism Analysis of the Decision Rules}
Figure~\ref{fig:tie_subqs} explains why the two decision rules in QGround are complementary.
Condition-wise verification first prevents useful evidence from being lost in a holistic judgment; preference-aware scoring then makes that evidence comparable across candidates.

\noindent\textbf{(1) Condition-wise verification: recovering valid targets from mixed evidence.}
Holistic matching gives the VLM only one output for a candidate.
When the evidence is mixed, this single outcome can be dominated by an uncertain cue: the ground-truth object may be rejected even though most conditions support it.
Condition-wise verification changes the decision unit from an overall match judgment to explicit condition checks.
As a result, supporting cues remain visible and can still contribute to the final decision.
In Figure~\ref{fig:tie_subqs}, this reduces the ground-truth rejection rate from 44.8\% to 31.0\%.

\noindent\textbf{(2) Preference-aware scoring: breaking ties among candidates with similar hard evidence.}
Condition-wise verification alone still produces hard condition outcomes.
This can make several candidates indistinguishable when they share the same satisfied/violated pattern, which increases tied-distractor cases from 26.9\% to 34.0\%.
Preference-aware scoring resolves this by reading the strength of support and rejection for each condition rather than only its hard outcome.
The continuous evidence separates candidates with the same binary pattern: QGround produces no tied distractors and accepts the ground truth as the only match in 54.1\% of cases.

\definecolor{tieRed}{RGB}{255,51,0}
\definecolor{tieOrange}{RGB}{255,153,51}
\DeclareRobustCommand{\redpieicon}{\tikz[baseline=-0.55ex,scale=0.12]{\fill[tieRed] (0,0) circle (1); \fill[white] (0,0)--(90:1) arc[start angle=90,end angle=25,radius=1]--cycle;}}
\DeclareRobustCommand{\orangepieicon}{\tikz[baseline=-0.55ex,scale=0.12]{\fill[tieOrange] (0,0) circle (1); \fill[white] (0,0)--(90:1) arc[start angle=90,end angle=25,radius=1]--cycle;}}

\begin{figure}[H]
\centering
\includegraphics[width=\linewidth]{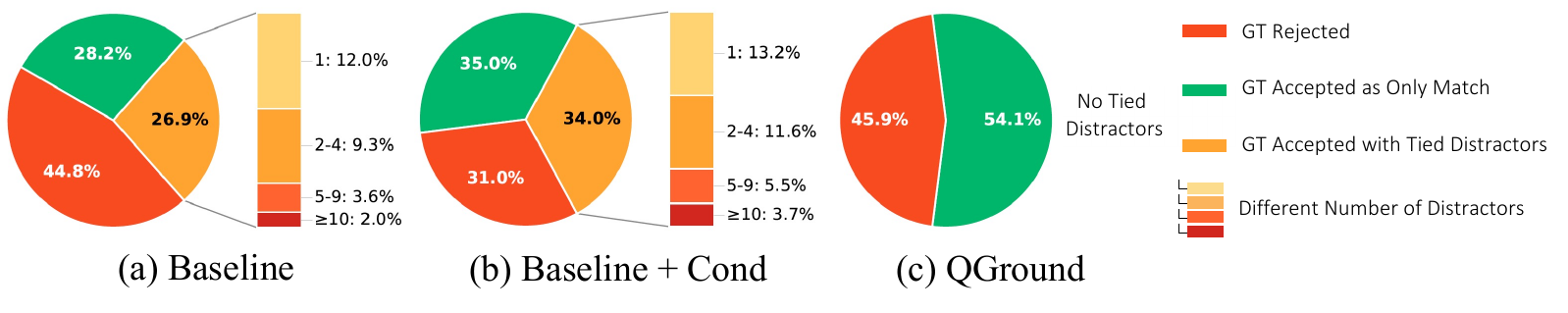}
\caption{
\textbf{Detailed analysis of the two decision rules in Table~\ref{tab:ablation_rules}}, based on Acc@0.25.
Condition-wise verification rejects fewer ground-truth objects by checking explicit evidence separately (smaller \protect\redpieicon{} in (b)).
Preference-aware scoring converts hard matches into ranked candidate preferences, removing tied distractors in the final decision (no \protect\orangepieicon{} in (c)).
}
\label{fig:tie_subqs}
\end{figure}

\subsection{Effect of the Number of Views} 
This section studies how many views should be retained for each candidate.

\begin{figure}[H]
\centering
\includegraphics[width=0.72\textwidth]{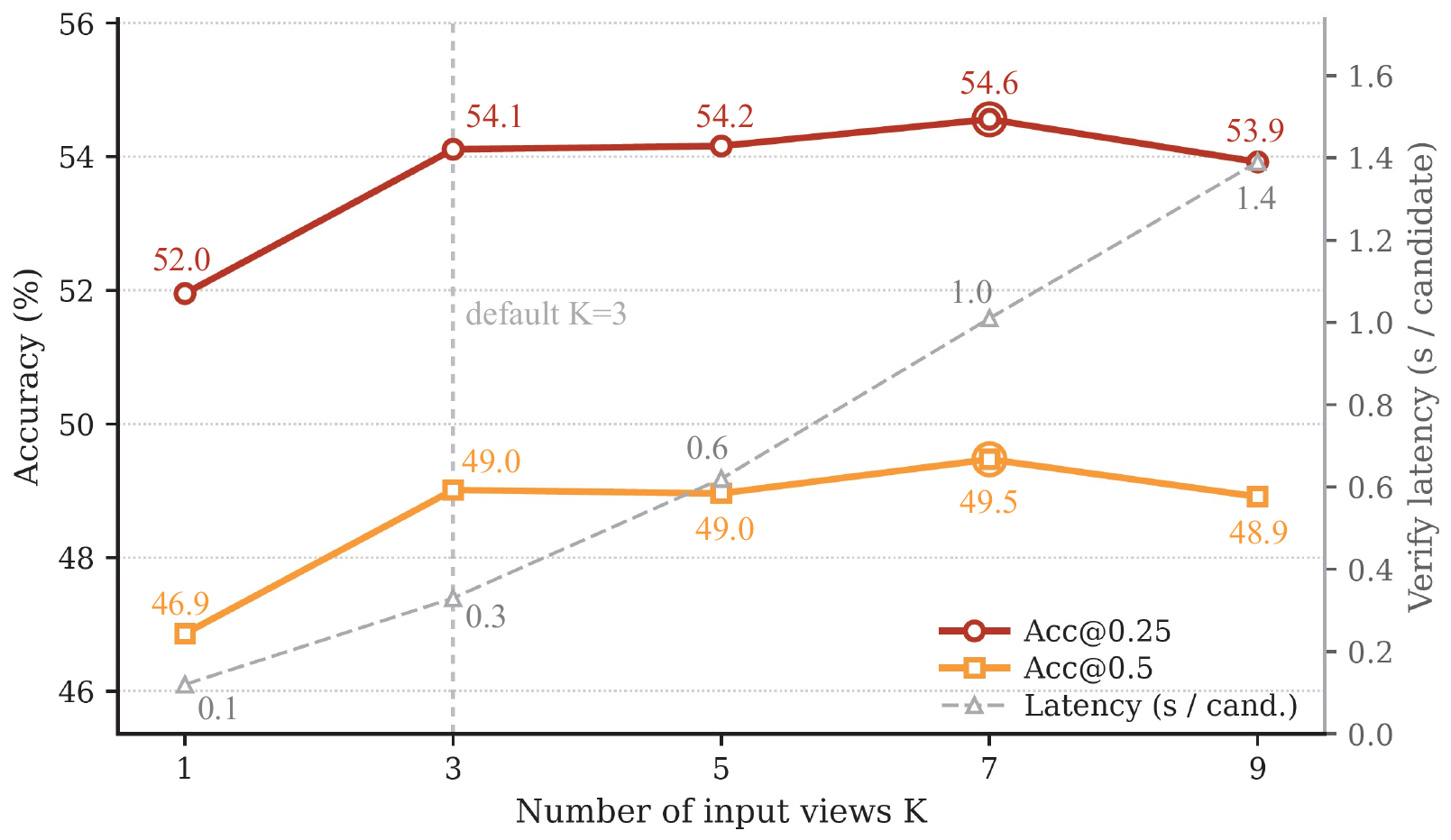}
\caption{
\textbf{Effect of the number of selected views.}
The left axis reports grounding accuracy, and the right axis reports verification latency in seconds per candidate.
Accuracy improves clearly from $K{=}1$ to $K{=}3$, while larger $K$ brings smaller gains with steadily higher latency.
This trade-off motivates the default choice of $K{=}3$.
}
\label{fig:k_view_curve}
\end{figure}

Figure~\ref{fig:k_view_curve} examines the accuracy--latency trade-off controlled by the number of selected views.
Using more than one view is important: moving from $K{=}1$ to $K{=}3$ substantially improves grounding accuracy by exposing complementary evidence for the same candidate.
After this point, the accuracy curve begins to saturate, whereas the verification latency on the right axis continues to grow with each additional view.
Thus, larger view sets provide increasingly limited evidence gain at a steadily higher per-candidate cost.
We use $K{=}3$ by default because it captures the main multi-view benefit while keeping verification efficient.

\subsection{Contribution of Condition Types}

This section examines how category, attribute, and context/relation conditions contribute to grounding.
All variants follow the default QGround pipeline, with candidate construction, category filtering, view selection, and preference scoring held fixed.
\textit{Category only} ranks candidates using the category-verification score alone; \textit{+ Attribute} adds the scores of attribute conditions.
\textit{Full conditions} sums the scores of the complete condition set, further including context and relations.

\begin{table}[H]
\centering
\caption{\textbf{Ablation of condition types on ScanRefer.}
All variants use LLaVA-OV-7B and the same candidate-ranking pipeline. Full conditions add context and relation evidence.}
\label{tab:supp_condition_types}
\small
\setlength{\tabcolsep}{6pt}
\begin{tabular}{l|cc|cc|cc}
\toprule
\multirow{2}{*}{\textbf{Condition set}} & \multicolumn{2}{c|}{\textbf{Unique}} & \multicolumn{2}{c|}{\textbf{Multiple}} & \multicolumn{2}{c}{\textbf{Overall}} \\
& \textbf{Acc@0.25} & \textbf{Acc@0.5} & \textbf{Acc@0.25} & \textbf{Acc@0.5} & \textbf{Acc@0.25} & \textbf{Acc@0.5} \\
\midrule
Category only & 78.8 & 72.9 & 33.8 & 30.1 & 42.5 & 38.4 \\
$+$ Attribute & 78.7 & 72.9 & 38.1 & 34.1 & 46.0 & 41.6 \\
Full conditions & 79.7 & 74.3 & 47.9 & 42.9 & 54.1 & 49.0 \\
\bottomrule
\end{tabular}
\end{table}

Table~\ref{tab:supp_condition_types} shows that category evidence alone is effective on \textit{Unique} queries but insufficient on \textit{Multiple} queries.
Adding attributes improves \textit{Multiple} Acc@0.25/Acc@0.5 by 4.3/4.0 points; including context and relations adds a further 9.8/8.8 points.
The smaller changes on \textit{Unique} are consistent with ScanRefer's dataset structure: \textit{Unique} targets have no same-category distractors, whereas \textit{Multiple} targets do.
Under this setting, adding attributes and relations yields larger gains on queries with same-category distractors.
The full condition set achieves the highest accuracy on both query groups.

\subsection{Alternative Aggregation Rules}

This section examines common aggregation alternatives to QGround's summation, including \textit{Hard voting}, \textit{Rank aggregation}, and \textit{Log-odds sum}.
All variants reuse the same LLaVA-OV-7B YES/NO probabilities for each candidate--condition pair, without rerunning the VLM.
\textit{Hard voting} gives a candidate one vote for each question with $\mathrm{Score}(o_i,q_j)>0$ and sums its votes.
\textit{Rank aggregation} assigns each candidate per-question ranking points from 1 (lowest preference) to $N$ (highest among $N$ candidates), averages points for ties, and sums the points across questions.
\textit{Log-odds sum} sums $\ln[p_{\text{yes}}(o_i,q_j)/p_{\text{no}}(o_i,q_j)]$ across questions, flooring each probability at $10^{-6}$.
\textit{Sum (Ours)} directly sums $\mathrm{Score}(o_i,q_j)$ over all questions, without weighting or normalization.
Each rule selects the candidate with the highest aggregate score.

An additional oracle-style \textit{Type-weighted sum} tests whether optimally chosen weights can substantially improve on summation.
It weights three positional groups: the first question (category), the second question when attributes are parsed, and all remaining questions.
The group preferences are summed before weighting.
The first two weights are searched from 0 to 4 in steps of 0.1, with the third set to 0 or 1.
The reported weights $(1.7,0.9,1.0)$ are selected to maximize accuracy on the evaluation set itself, providing an oracle-style reference rather than a held-out result.

Table~\ref{tab:supp_aggregation} shows that summation reaches 54.1\%/49.0\%, outperforming the other fixed rules.
Even the oracle-style weighted variant improves accuracy by only 0.3/0.3 points, suggesting limited benefit from type weighting in this setting.
Summation, the default setting of QGround, achieves comparable performance without tuning weights.

\begin{table}[H]
\centering
\caption{\textbf{Alternative aggregation rules on ScanRefer with LLaVA-OV-7B.}
The gray row is an oracle-style reference with weights selected on the evaluation set; all other rules use fixed aggregation.}
\label{tab:supp_aggregation}
\small
\setlength{\tabcolsep}{12pt}
\begin{tabular}{lcc}
\toprule
\textbf{Aggregation} & \textbf{Acc@0.25} & \textbf{Acc@0.5} \\
\midrule
Hard voting & 49.1 & 44.5 \\
Rank aggregation & 50.4 & 45.8 \\
Log-odds sum & 53.2 & 48.3 \\
Sum (Ours) & 54.1 & 49.0 \\
\midrule
\textcolor{gray}{Type-weighted sum (Oracle)} & \textcolor{gray}{54.4} & \textcolor{gray}{49.3} \\
\bottomrule
\end{tabular}
\end{table}

\subsection{Proposal and Label Quality}

This section examines how proposal quality and category labels affect grounding accuracy.
The variants in Table~\ref{tab:supp_proposal_label} retain QGround's condition decomposition and decision rules while changing the candidate inputs or category-matching strategy.
With Mask3D proposals, \textit{Exact} matches candidate labels only to the parsed target category, whereas \textit{Semantic} uses QGround's default open-vocabulary category matching.
The two \textit{GT} variants supply ground-truth labels with Mask3D proposals, or ground-truth boxes and labels together.

Semantic matching improves over exact matching by 4.6/4.0 points at Acc@0.25/Acc@0.5, mitigating mismatches between proposal labels and the target category.
Ground-truth labels improve accuracy further, indicating that label-related errors remain despite semantic matching.
To examine proposal quality separately from label correctness, the \textit{Mask3D / GT} and \textit{GT / GT} rows use ground-truth labels in both settings.
Replacing Mask3D proposals with ground-truth boxes improves Acc@0.5 by 13.3 points on \textit{Unique} and 10.6 points on \textit{Multiple}; in both groups, the gain is larger than at Acc@0.25.
Correcting labels alone is therefore insufficient: proposal quality remains a substantial bottleneck, especially at the stricter IoU threshold.

\begin{table}[H]
\centering
\caption{\textbf{Effect of proposal and label quality on ScanRefer.}
``Semantic'' is QGround's open-vocabulary label matching; ``Exact'' keeps only the parsed label; and ``GT'' supplies ground-truth boxes or labels as indicated.}
\label{tab:supp_proposal_label}
\footnotesize
\setlength{\tabcolsep}{4pt}
\begin{tabular*}{\linewidth}{@{\extracolsep{\fill}}ll|cc|cc|cc}
\toprule
\multirow{2}{*}{\textbf{Proposal}} & \multirow{2}{*}{\textbf{Label}} & \multicolumn{2}{c|}{\textbf{Unique}} & \multicolumn{2}{c|}{\textbf{Multiple}} & \multicolumn{2}{c}{\textbf{Overall}} \\
& & \textbf{Acc@0.25} & \textbf{Acc@0.5} & \textbf{Acc@0.25} & \textbf{Acc@0.5} & \textbf{Acc@0.25} & \textbf{Acc@0.5} \\
\midrule
Mask3D & Exact & 75.9 & 70.9 & 43.1 & 38.7 & 49.5 & 45.0 \\
Mask3D & Semantic & 79.7 & 74.3 & 47.9 & 42.9 & 54.1 & 49.0 \\
Mask3D & GT & 86.0 & 77.2 & 53.2 & 47.0 & 59.6 & 52.9 \\
GT & GT & 91.2 & 90.5 & 57.8 & 57.6 & 64.3 & 64.0 \\
\bottomrule
\end{tabular*}
\end{table}

\section{Additional Discussion}
\label{suppsec_discussion}
This section provides stage-wise pipeline diagnostics, a matched-backbone efficiency comparison, and details of the thinking-based comparison.
The pipeline diagnostics use the full ScanRefer validation set with LLaVA-OV-7B; the comparison settings are specified in their respective subsections.

\subsection{Stage-Wise Pipeline Diagnostics}

Table~\ref{tab:supp_pipeline_stages} separates candidate availability, condition evidence, and final selection to locate grounding bottlenecks.
Each entry reports the percentage of validation queries meeting the criterion at the specified IoU threshold.
Proposal coverage requires only sufficient overlap with the target box; the correct-category reference additionally requires agreement with the ground-truth category.
The actual pipeline instead uses the parsed category and semantic expansion to filter proposals, then selects observable views.
For the retained target-matching candidates, rows 4--6 cumulatively check positive signed preferences for category, attributes, and all conditions.
These diagnostic checks are separate from the final QGround prediction, which ranks candidates by their summed preferences without imposing all-positive requirements.
The holistic baseline uses the same VLM, candidates, and views.

\begin{table}[H]
\centering
\caption{\textbf{Stage-wise ScanRefer pipeline diagnostics.}
Values are percentages of validation queries meeting each criterion. Rows 4--6 are diagnostic positive-evidence checks; row 7 reports default QGround accuracy.}
\label{tab:supp_pipeline_stages}
\footnotesize
\setlength{\tabcolsep}{4pt}
\resizebox{\linewidth}{!}{\begin{tabular}{l|cc|cc|cc}
\toprule
\multirow{2}{*}{\textbf{Diagnostic criterion}} & \multicolumn{2}{c|}{\textbf{Unique}} & \multicolumn{2}{c|}{\textbf{Multiple}} & \multicolumn{2}{c}{\textbf{Overall}} \\
& \textbf{IoU$\geq$0.25} & \textbf{IoU$\geq$0.5} & \textbf{IoU$\geq$0.25} & \textbf{IoU$\geq$0.5} & \textbf{IoU$\geq$0.25} & \textbf{IoU$\geq$0.5} \\
\midrule
1. Proposal covers target & 95.8 & 88.9 & 92.7 & 83.8 & 93.3 & 84.8 \\
1b. $+$ Correct proposal category & 85.3 & 79.6 & 77.4 & 70.4 & 78.9 & 72.2 \\
2. Semantic category filter & 84.3 & 78.9 & 80.6 & 73.2 & 81.3 & 74.3 \\
3. $+$ Observable selected view & 84.2 & 78.8 & 80.5 & 73.0 & 81.2 & 74.2 \\
4. $+$ Positive category evidence & 83.3 & 78.0 & 79.0 & 71.8 & 79.8 & 73.0 \\
5. $+$ Positive attribute evidence & 82.4 & 77.2 & 77.3 & 70.2 & 78.3 & 71.5 \\
6. $+$ Positive evidence for all conditions & 81.6 & 76.4 & 76.2 & 69.2 & 77.2 & 70.6 \\
7. Final QGround prediction & 79.7 & 74.3 & 47.9 & 42.9 & 54.1 & 49.0 \\
\midrule
Holistic matching baseline & 68.2 & 63.7 & 32.9 & 29.7 & 39.8 & 36.3 \\
\bottomrule
\end{tabular}}
\end{table}

The reduction from proposal coverage to the correct-category reference shows that box overlap alone does not ensure that the target has a correct proposal label.
Relative to this reference, semantic filtering slightly lowers retention on \textit{Unique} but raises it on \textit{Multiple}.
The filter can exclude correctly labelled proposals when the parsed category is wrong, while semantic expansion can recover target proposals assigned related labels.
The comparison thus reflects both query parsing and semantic label matching, rather than an isolated gain from expansion.

Requiring an observable view removes few additional targets, but view availability does not guarantee reliable condition evidence.
Likewise, positive condition evidence does not guarantee correct selection: on \textit{Multiple}, the all-positive diagnostic rate exceeds final accuracy by 26.3 points at IoU 0.5.
A target can receive support for every condition yet lose to a competing candidate with a higher aggregate score.

The stage-wise analysis suggests that proposal coverage and category filtering constrain target availability, while using condition evidence to distinguish the target from same-category candidates remains a key downstream challenge.

\subsection{Efficiency Comparison}

This section supplements the main efficiency analysis with a backbone- and hardware-matched comparison of SeeGround and QGround.
Both use Qwen2-VL-7B on one NVIDIA L40.
Table~\ref{tab:supp_controlled_efficiency} separates query processing from VLM grounding; reported totals sum these costs, with QGround's candidate verification counted sequentially.
SeeGround generates an object selection through autoregressive decoding.
QGround instead reads YES/NO token probabilities directly as condition preferences, avoiding generation of a textual judgment.
All conditions for one candidate share a single masked-attention forward pass, rather than requiring a separate pass per condition.

{\setlength{\intextsep}{4pt}\begin{table}[H]
\centering
\caption{\textbf{Backbone- and hardware-matched efficiency comparison.}
SeeGround and QGround use Qwen2-VL-7B on one NVIDIA L40. Total time sums query processing and VLM grounding, with sequential candidate verification for QGround.}
\label{tab:supp_controlled_efficiency}
\small
\setlength{\tabcolsep}{4pt}
\begin{tabular*}{\linewidth}{@{\extracolsep{\fill}}lcc}
\toprule
\textbf{Item} & \textbf{SeeGround} & \textbf{QGround} \\
\midrule
Render / stitch & render 1 view & none \\
VLM grounding calls & 1 & 1 / candidate (8.16 avg.) \\
Grounding decode tokens & about 70 & 0 \\
Query processing time & 0.5 s & 3.5 s \\
VLM grounding time / query & 2.5 s & 0.27 s $\times$ 8.16 $\approx$ 2.2 s \\
Total time & 3.0 s & 5.7 s \\
\bottomrule
\end{tabular*}
\end{table}
}

Decoding-free verification takes 0.27 seconds per candidate, with all conditions scored together.
For the average 8.16 retained candidates, sequential verification costs approximately 2.2 seconds per query, slightly below SeeGround's 2.5-second grounding time.
Query processing takes 3.5 seconds for QGround versus 0.5 seconds for SeeGround, accounting for QGround's higher total time.
The comparable grounding-stage cost with Qwen2-VL-7B complements the accuracy gains reported in Table~\ref{tab:scanrefer}: with both methods using Qwen2-VL-72B, QGround improves Acc@0.25/Acc@0.5 by 8.7/7.9 points over SeeGround.

\subsection{Details of the Thinking-Based Comparison}
\label{suppsec_thinking_prompt}
For the comparison in Table~\ref{tab:think_comparison}, the thinking-based baseline uses the same candidate objects and multi-view scene inputs as QGround, with each evaluated candidate marked by a red bounding box.
Qwen3-VL-Thinking-8B uses its built-in thinking mode to generate reasoning and return one candidate-level YES/NO judgment.
To match the model family and parameter scale, QGround uses the corresponding Qwen3-VL-Instruct-8B variant for explicit condition verification and preference scoring.
The prompt below requests concise checks of category, attributes, and spatial relations in order, but does not require a separate output for each individual condition in the description.

\newcommand{\thinkingtablestyle}[2]{\setlength{\tabcolsep}{#1}\renewcommand{\arraystretch}{#2}\centering\footnotesize}

{
\thinkingtablestyle{6pt}{1.00}
\LTcapwidth=\textwidth
\setlength{\LTpre}{6pt}
\setlength{\LTpost}{6pt}
\begin{longtable}{@{}p{1.0\linewidth}@{}}
\caption{\textbf{Prompt for the thinking-based VLM baseline.} The prompt asks the thinking model to verify one red-boxed candidate against the referring description and output a final YES/NO decision. The \textcolor{bluecolor}{\{placeholders\}} denote variables in the input template.}
\label{tab:thinking_prompt}
\\* \toprule
\textbf{Thinking\_Based\_Verification\_Prompt} \\* \midrule
You are a visual grounding judge. You will see ONE candidate object marked with a RED bounding box across multiple viewpoint images of an indoor 3D scene. \\
Your task: decide whether this candidate matches the natural-language description. Verify each of these in order, but be CONCISE -- one short sentence per check is enough: \\
1. Category -- is the candidate the same object class the description refers to? If not, answer NO. \\
2. Attributes -- color, material, shape, size, state. Do the visible attributes match what the description says, or at least not contradict it? \\
3. Spatial relations -- if the description mentions location or relations to other objects, do the surrounding views support that? \\
Keep your reasoning short (a few sentences total, no bullet lists, no repetition). Then end with EXACTLY one line: \\
\mbox{Final answer: YES or Final answer: NO} \\
\medskip
Query: \\
\textcolor{bluecolor}{\{Description $\mathcal{T}$\}} \\
\textcolor{bluecolor}{Candidate object (red bounding box), shown in \{N\} views:} \\
\textcolor{bluecolor}{\{View $v^i_k$\}} \quad (repeat for $N$ red-boxed views) \\
\textcolor{bluecolor}{Verify briefly: (1) category, (2) visible attributes (color/material/shape/size), (3) spatial relations from the description. Then end with: Final answer: YES or Final answer: NO}
\\ \bottomrule
\end{longtable}
}

\section{More Visualization Results}
\label{suppsec_visual}
\textbf{{This supplementary is for Section~\ref{sec:exp} of the main paper}}.

\begin{figure}[H]
\centering
 \includegraphics[width=0.90\textwidth]{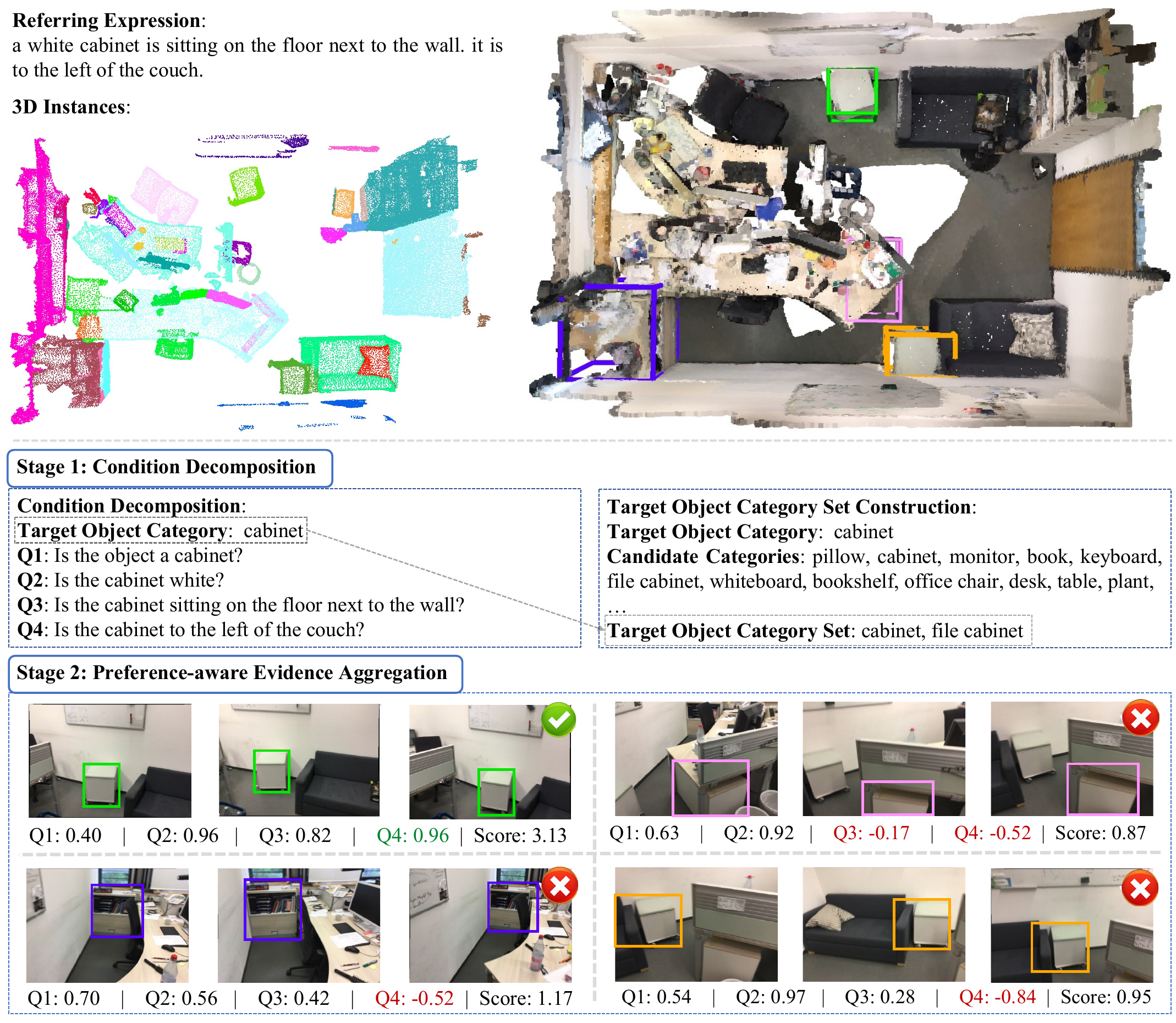}
\caption{
\textbf{A full demo of QGround.} \textbf{Top:} Input referring expression, 3D scene, and Mask3D~\cite{schult2022mask3d} instance proposals. \textbf{Bottom:} QGround first decomposes the expression into a target category $c$ and verifiable grounding conditions $\mathcal{Q}$, then expands $c$ into a category set $\mathcal{C}$ for open-vocabulary candidate filtering. Retained candidates are evaluated from object-centric views with preference-aware condition verification, and the final object is selected by aggregating condition-level support and rejection.
}
\label{fig:full_demo}
\end{figure}

\noindent\textbf{A Full Demo of QGround.}
Figure~\ref{fig:full_demo} presents a complete example of QGround on a real 3D indoor scene. Mask3D~\cite{schult2022mask3d} first produces 74 instance proposals. QGround parses the referring expression into a target category and verifiable grounding conditions, then expands the category into a small category set containing \emph{cabinet} and \emph{file cabinet}. This filtering step keeps 7 candidate objects. For representative candidates, the figure shows the selected object-centric views and the condition-level preference signals read from the 2D VLM. The final prediction is obtained by aggregating support and rejection across conditions, rather than by counting hard ``YES'' responses.

\begin{figure}[H]
\centering
 \includegraphics[width=0.98\textwidth]{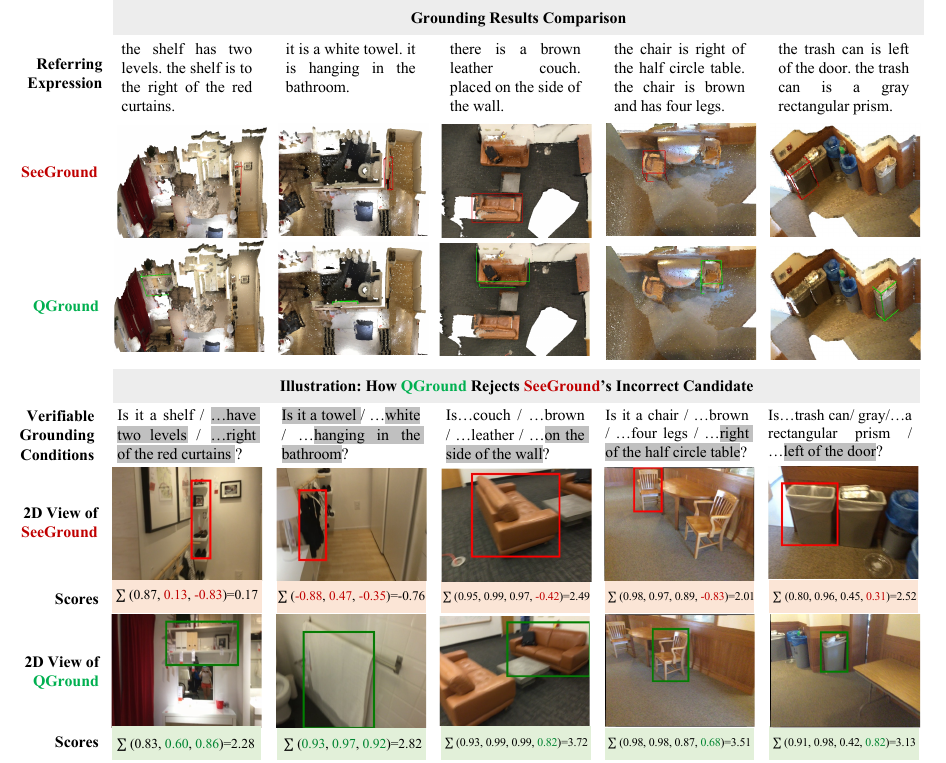}
\caption{
\textbf{Additional qualitative comparison with condition-wise preference aggregation.}
The top rows compare the final grounding results of SeeGround and QGround under the same Mask3D~\cite{schult2022mask3d} candidate set.
The bottom rows show QGround's condition-level evidence: decomposed conditions produce support and rejection signals for each candidate, making the final ranking more interpretable than a holistic grounding decision.
}
\label{fig:comp_sota_supp}
\end{figure}

\noindent\textbf{More Qualitative Comparison.}
Figure~\ref{fig:comp_sota_supp} provides additional qualitative comparisons between QGround and SeeGround on challenging referring expressions. Both methods operate on the same Mask3D candidate set, but they expose different decision behaviors: SeeGround makes a holistic set-selection decision, whereas QGround builds the ranking from condition-level support and rejection. Visual explanations help connect model decisions to the image evidence supporting them~\cite{2025explain}. The visualized evidence shows which attributes or relations support the target and which cues reject distractors, making the final decision easier to inspect.

\end{document}